\documentclass[10pt,twocolumn,letterpaper]{article}
\usepackage{preprint}
\title{ChronoTube-4D: Ray Localization and Pre-Selection Ranking\\for Sparse Multi-Camera 3D Detection}

\usepackage{microtype}
\usepackage{flushend}
\AtBeginDocument{\raggedbottom}
\usepackage{tikz}
\usetikzlibrary{arrows.meta,calc}

\newcommand{\methodname}{ChronoTube-4D\xspace}
\newcommand{\nusc}{nuScenes\xspace}

\newcommand{\so}[1]{\mathrm{SO}(#1)}

\definecolor{archInk}{HTML}{19334C}
\definecolor{archSteel}{HTML}{597C9E}
\definecolor{archIce}{HTML}{EAF1F7}
\definecolor{ctNavy}{RGB}{33,69,119}
\definecolor{ctTeal}{RGB}{0,115,108}
\definecolor{ctCoral}{RGB}{177,71,35}
\definecolor{ctSlate}{RGB}{72,84,99}

\newcommand{\TODO}[1]{}
\newcommand{\todo}[1]{}
\newcommand{\authorA}[1]{}
\newcommand{\authorB}[1]{}

\definecolor{linkblue}{rgb}{0.21,0.49,0.74}
\usepackage[pagebackref,breaklinks,colorlinks,allcolors=linkblue]{hyperref}
\hypersetup{pdftitle={\thetitle}}

\author{%
  Xiehe Huang \qquad Jian Qin \qquad Feng Ding \qquad Donghao Zhang \qquad Shan Tian\\[4pt]
  DeepWay\\[3pt]
  {\ttfamily\small \{huangxiehe, qinjian, tianshan\}@deepway.ai \qquad xiehe.huang@bupt.cn}%
}

\begin{document}
\maketitle
\suppressfloats[t]

\begin{abstract}
A multi-camera detector can localize a car accurately and still discard that estimate in favor of a higher-scoring duplicate along the same viewing ray.
We present \methodname, an online 3D detector and tracker that uses sparse queries to estimate object depth, rank competing boxes and maintain identities across frames.
We seed queries by adding a learned surface-to-center offset to the estimated surface depth.
The decoder accounts for camera exposure times and compares overlapping views at seven positions along a ray to refine depth.
Before selecting 300 query--class pairs, a learned head estimates how well each candidate will match an object at four distance thresholds.
Gaussian transmittance provides a visibility cue for ranking the retained pairs.
Across frames, the detector gives established tracks priority over nearby proposals and carries them through brief gaps in visibility.
On \nusc validation, enabling the learned match score on fixed candidates raises mAP from 48.76 to 49.86, with a 3.86-point gain in pedestrian AP.
Track priority and persistence improve mAP across four configurations.
At $256\times704$, YOLO26l reaches 50.48 mAP and 60.47 NDS at 158.3\,GMACs per six-camera sweep.
With ViT-L, single-pass inference reaches 59.46 mAP and 66.43 NDS on the test server using detector weights trained on 700 scenes.
A separate ViT-L model achieves 60.14 AMOTA on validation without an external tracker.
After supervised fine-tuning, ViT-L reaches 27.6 mAP on Argoverse~2 and 33.29 mAP on TruckDrive.
\end{abstract}

\section{Introduction}
\label{sec:intro}

Consider two predictions for the same car (\cref{fig:selection}).
Box A misses the true center by 5\,cm.
Box B misses it by 67\,cm along the viewing ray but scores higher.
With one prediction slot left, the detector keeps B.
At a matching radius of 0.5\,m, it misses a car it had already localized.

\begin{figure}[t]
  \centering
  \begingroup
  \begin{tikzpicture}[x=1cm,y=1cm,line join=round,line cap=round,
      font=\sffamily\footnotesize,
      callout/.style={inner sep=1.5pt,align=left},
      leader/.style={line width=.55pt,draw=ctSlate}]
    \fill[archIce!70] (0.56,0) -- (6.15,0.94) -- (6.15,-0.94) -- cycle;
    \draw[archSteel!45,line width=.45pt] (0.56,0) -- (6.15,0.94)
                                         (0.56,0) -- (6.15,-0.94);
    \fill[archInk,rounded corners=1pt] (0.04,-0.15) rectangle (0.40,0.15);
    \fill[archInk] (0.43,-0.07) -- (0.58,-0.17) -- (0.58,0.17) -- (0.43,0.07) -- cycle;
    \fill[white] (0.14,0.07) circle (0.028);
    \node[anchor=north west,inner xsep=0pt,text=archInk] at (0,-.24) {Camera};

    \def\unitsPerMeter{3.2}
    \coordinate (gt) at (2.92,0);
    \coordinate (a) at ($(gt)+(.05*\unitsPerMeter,0)$);
    \coordinate (b) at ($(gt)+(.67*\unitsPerMeter,0)$);
    \fill[archIce!48,opacity=.60] (gt) circle[radius=.5*\unitsPerMeter cm];
    \begin{scope}[shift={(gt)},scale=.895]
      \path[fill=archInk!12,rounded corners=3pt] (-.98,-.426) rectangle (1.085,.34);
      \foreach \side in {1,-1}{
        \begin{scope}[yscale=\side]
          \fill[archInk!50,rounded corners=.55pt] (-.77,.325) rectangle (-.48,.392)
            (.44,.325) rectangle (.75,.392);
          \fill[archSteel!95,rounded corners=.85pt] (.30,.32) -- (.34,.423) -- (.42,.453) -- (.40,.34) -- cycle;
        \end{scope}
      }
      \path[draw=archSteel!92,fill=archSteel!29,line width=.47pt,rounded corners=1pt]
        (-1,-.25) -- (-.96,-.33) -- (-.77,-.36) -- (.64,-.36) -- (.91,-.32)
        -- (1.01,-.22) -- (1.01,.22) -- (.91,.32) -- (.64,.36) -- (-.77,.36) -- (-.96,.33) -- (-1,.25) -- cycle;
      \path[fill=white!58!archIce,rounded corners=1pt]
        (-.91,.205) -- (-.83,.327) -- (.63,.327) -- (.9,.272) -- (.97,.19) -- (.45,.214) -- cycle;
      \path[fill=archSteel!45,rounded corners=1pt]
        (-.95,-.22) -- (.99,-.22) -- (.84,-.31) -- (.54,-.35) -- (-.79,-.35) -- (-.95,-.3) -- cycle;
      \fill[archSteel!76,rounded corners=2pt] (-.77,-.22) -- (-.43,-.33) -- (.39,-.32) -- (.64,-.23)
        -- (.64,.23) -- (.39,.32) -- (-.43,.33) -- (-.77,.22) -- cycle;
      \fill[archIce,rounded corners=1.45pt] (-.48,-.226) rectangle (.33,.226);
      \fill[white!80!archIce,rounded corners=1pt] (-.48,.159) rectangle (.33,.217);
      \foreach \side in {-1,1}{
        \begin{scope}[yscale=\side]
          \draw[archSteel!50,line width=.85pt] (-.71,.25) -- (-.46,.18) (.34,.18) -- (.62,.25);
          \draw[archSteel!30,line width=.78pt] (-.11,.22) -- (-.11,.34);
          \draw[white,line width=1.2pt] (.78,.287) -- (.91,.253) -- (.95,.204);
          \draw[archInk!78,line width=1.15pt] (-.97,.19) -- (-.94,.286) -- (-.86,.31);
        \end{scope}
      }
    \end{scope}
    \draw[ctTeal,fill=ctTeal!10,fill opacity=.12,line width=1pt]
      ($(a)+(-1.14,-.46)$) rectangle ($(a)+(1.14,.46)$);
    \draw[ctCoral,dashed,line width=1pt,fill=ctCoral!5,fill opacity=.45]
      ($(b)+(-1.14,-.46)$) rectangle ($(b)+(1.14,.46)$);

    \draw[archSteel,densely dotted,line width=.8pt] (gt) circle[radius=.5*\unitsPerMeter cm];
    \draw[preaction={draw=white,line width=1.5pt,opacity=.9},archInk!80,line width=.65pt,-{Stealth[length=4pt]}] (.60,0) -- (7.72,0);
    \node[anchor=south east,text=ctSlate] at (7.80,.03) {Ray};
    \node[callout,anchor=east,text=archSteel!92] (rad) at (1.63,1.38) {0.5\,m radius};
    \draw[archSteel!85,line width=.55pt] (rad.south east) -- ($(gt)+(135:.5*\unitsPerMeter)$);

    \draw[leader,preaction={draw=white,line width=1.4pt}] (gt) -- (2.60,-.78) -- (2.22,-.78);
    \node[callout,anchor=north,text=archInk] at (2.69,-.81) {True center};
    \draw[ctTeal,line width=.8pt,preaction={draw=white,line width=1.6pt}] (a) -- ++(0,.86) -- (5.354,.86);
    \draw[ctCoral,line width=.8pt] (b) -- ++(0,-.86) -- ++(.29,0);
    \filldraw[fill=archInk,draw=white,line width=.45pt] (gt) circle (1.7pt);
    \filldraw[fill=ctTeal,draw=white,line width=.45pt] (a) circle (1.95pt);
    \filldraw[fill=ctCoral,draw=white,line width=.45pt] (b) ++(-.08,-.08) rectangle ++(.16,.16);

    \node[callout,anchor=west,text=ctTeal] at (4.53,1.10)
      {\textbf{A}\quad 0.05\,m error\quad score 0.48};
    \node[callout,anchor=west,text=ctCoral] at (4.53,-1.10)
      {\textbf{B}\quad 0.67\,m error\quad score 0.56};
  \end{tikzpicture}
  \endgroup
  \par\smallskip
  \begingroup
  \footnotesize
  \setlength{\tabcolsep}{2pt}
  \begin{tabular*}{.96\linewidth}{@{\extracolsep{\fill}}lcccc@{}}
    \toprule
    \multicolumn{5}{c}{\textbf{Training targets with both boxes present}} \\
    Visit order & 0.5\,m & 1\,m & 2\,m & 4\,m \\
    \midrule
    B then A & \textcolor{ctTeal}{A} & \textcolor{ctCoral}{B} & \textcolor{ctCoral}{B} & \textcolor{ctCoral}{B} \\
    A then B & \textcolor{ctTeal}{A} & \textcolor{ctTeal}{A} & \textcolor{ctTeal}{A} & \textcolor{ctTeal}{A} \\
    \bottomrule
  \end{tabular*}
  \endgroup
  \caption{\textbf{Which box matches the car?}
    Only A matches at 0.5\,m. At 1, 2 and 4\,m, the first box visited wins.
    Center errors and the radius are to scale.}
  \label{fig:selection}
\end{figure}
\input{figures/fig2_architecture}

Points along a viewing ray project to the same pixel, so boxes at different depths can share much of their image evidence~\cite{liu2024raydn}.
An overlapping camera can separate them even in a stationary scene.
For moving objects, timing also matters.
At 15\,m/s a car travels 0.75\,m between exposures 50\,ms apart, farther than the tightest \nusc matching radius.

Even with accurate depth, the ranking target can favor B.
Under greedy matching, the first prediction within each radius claims the object.
If B comes first, it wins at 1, 2 and 4\,m, leaving only the 0.5\,m match for A.
If A comes first, it wins all four.
Widening the suppression region can group both boxes together, but the higher score still wins.
Once A falls outside the candidate budget, reordering the retained boxes cannot recover it.

The decision also matters across frames.
After an occlusion, replacing an established track with a confident new proposal can discard its motion history and identity.
Keeping every old track leaves fewer slots for new objects.

\methodname uses a common set of sparse queries for these decisions (\cref{fig:arch}).
Our contributions span three stages of the detector.
\begin{itemize}[leftmargin=*,itemsep=2pt,topsep=3pt]
  \item \textbf{Localizing objects along rays.}
  We initialize depth from surface and thickness estimates, preserve heading under planar rotation and project moving boxes at each exposure time.
  Seven samples in an overlapping view guide a metric depth correction (\cref{sec:sampling,sec:depth}).

  \item \textbf{Ranking before selection.}
  We combine one-to-one duplicate penalties with a head that compares neighboring queries before selecting 300 query--class pairs.
  On fixed candidates the learned score adds 1.11 and 1.10 mAP at two checkpoints (\cref{sec:ranking,sec:exp_ablation}).

  \item \textbf{Maintaining track identity.}
  We prioritize established tracks and transfer IDs to new queries after occlusions.
  The memory policy improves detection by 0.25--0.80 mAP across four configurations at fixed weights (\cref{sec:training,sec:exp_track}).
\end{itemize}

\section{Related Work}
\label{sec:related}

\paragraph{Ranking before selection.}
Sparse4D~v3~\cite{lin2023sparse4dv3} adjusts classification scores with predicted localization quality.
Hu \etal~\cite{hu2018relation} model relations between 2D boxes and average duplicate-removal predictions across overlap thresholds.
RARE~\cite{park2026rare} ranks several 3D hypotheses for an object in a single image.
Most closely related, Osterburg \etal~\cite{osterburg2026learned} rescore LiDAR detections before top-$K$ selection and use greedy matching at successive distances to construct a binary target.
We use the camera decoder's query features together with neighborhood geometry, predict a separate outcome for every class and radius, and retain circular non-maximum suppression (NMS).
The separate radius predictions expose the conflict in \cref{fig:selection}.
We use one-to-one assignments to supervise the ordering of nearby duplicates independently of their greedy visit order.

\paragraph{Where to sample.}
Multi-camera detectors aggregate image features on a bird's-eye-view (BEV) grid~\cite{li2022bevformer,park2023solofusion,li2024bevnext,zhang2024geobev} or at sparse 3D locations.
DETR3D~\cite{wang2022detr3d} projects learned queries into images.
StreamPETR~\cite{wang2023streampetr} and Sparse4D~v3~\cite{lin2023sparse4dv3} propagate queries across frames, while SparseBEV~\cite{liu2023sparsebev} samples adaptively from BEV query columns.
MV2D~\cite{wang2023mv2d}, Far3D~\cite{jiang2024far3d} and QAF2D~\cite{ji2024qaf2d} use 2D detections or detection heads to initialize 3D queries.
Our seeder lifts peaks on image feature maps directly, without an external 2D box detector.

\paragraph{Depth along a ray.}
RayDN~\cite{liu2024raydn} samples hard negatives along viewing rays during training.
RayFormer~\cite{chu2024rayformer} samples along ray segments for image and BEV features.
ORA3D~\cite{roh2022ora3d} uses stereo disparity between overlapping views for depth supervision.
We compare one feature in a reference view with several features in a second view to predict a displacement along the ray.

\paragraph{Track identity.}
PF-Track~\cite{pang2023pftrack} propagates object queries over time.
ADA-Track~\cite{ding2024adatrack} alternates detection and association.
We compare IDs maintained inside the detector with external online association and examine how retaining temporarily unobserved queries affects both detection and tracking.

\section{ChronoTube-4D}
\label{sec:method}

\methodname takes calibrated surround images, exposure timestamps and ego poses.
At each sweep it updates a sparse set of 3D queries~\cite{wang2023streampetr,lin2023sparse4dv3}.
Each query has a feature $\mathbf q_i\in\mathbb R^{256}$ and an 11-dimensional box state.
A single-frame decoder layer initializes fresh queries.
Five joint layers refine these queries alongside persistent queries from previous sweeps.
The final head compares candidates before admission to a limited output set (\cref{fig:arch}).
Inference uses neither future sweeps nor a dense 3D voxel grid.

\subsection{Sampling a moving object}
\label{sec:sampling}

\paragraph{Initializing queries.}
We downweight nonmaxima within $3\times3$ neighborhoods on the stride-8 feature map $P_3$ and a band of the stride-4 map $P_2$.
For each selected $P_3$ location we unproject two hypotheses along its viewing ray.
The first adds a predicted thickness to a focal-length-adjusted surface depth.
The second places a gated hypothesis farther away, allowing a seed behind a potential occluder.
The $P_2$ branch generates only the first hypothesis.
A small set of static anchors supplements the image seeds.

For the $288\times768$ YOLO26l model, each camera contributes 42 locations on $P_3$ and 16 on $P_2$.
With six cameras and 96 static anchors this gives $6(2\cdot42+16)+96=696$ initial candidates.
After layer~0 we retain 192 fresh queries and combine them with 384 persistent slots.
The compact models thus use $N=576$ joint queries.
The $512\times1408$ and ViT-L models use $N=900$ (300 fresh and 600 persistent).

\paragraph{State and planar yaw continuity.}
A car's outline can reveal its axis even when the front and rear are hard to distinguish.
We encode the axis by $(\sin 2\theta_i,\cos 2\theta_i)$ and its polarity by a logit $\ell_i$.
Together with the center $\mathbf p_i$, three log dimensions and planar velocity $\mathbf v_i$, these give the 11 state variables.
The canonical angle $\theta_i\in(-\pi/2,\pi/2]$ defines an axis vector $\mathbf e_i=(\cos\theta_i,\sin\theta_i)^\top$.
The directed heading is $\mathbf h_i=\operatorname{sgn}_{+}(\ell_i)\mathbf e_i$, with $\operatorname{sgn}_{+}(0)=+1$.

We express positions and world velocities in the reference LiDAR coordinate frame at sweep time $t$.
A stationary object has zero velocity.
Between sweeps we advance the center under constant velocity and use ego motion to transform it to the new frame.
This transformation can reverse the canonical axis vector.
For example, a heading rotating from $70^\circ$ to $110^\circ$ ends with a canonical angle of $-70^\circ$.
Keeping the old polarity would turn the box around.

For a planar rotation $R\in\so{2}$ we rotate the full heading $\mathbf h'_i=R\mathbf h_i$ and decode the new canonical axis $\mathbf e'_i$.
We update the polarity by
\begin{equation}
  \ell'_i=\operatorname{sgn}_{+}\!\big((\mathbf h'_i)^\top\mathbf e'_i\big)
          \operatorname{clip}(|\ell_i|,0.05,10).
  \label{eq:yaw_update}
\end{equation}
Since $\mathbf e'_i$ is parallel or antiparallel to $\mathbf h'_i$, the sign change exactly cancels an axis reversal at $\pm\pi/2$ (Supplement~\S A).

\paragraph{Exposure compensation.}
The calibrated projection $\Pi_v$ includes the ego pose at camera exposure time $t_v$.
It already accounts for ego motion between $t$ and $t_v$.
To account for target motion we sample the current image pyramid at
\begin{equation}
  \mathbf u_{ipv}=\Pi_v\!\left(\mathbf x_{ip}+
    (t_v-t)[\tilde{\mathbf v}_i^\top,0]^\top\right).
  \label{eq:projection}
\end{equation}
Here $\mathbf x_{ip}$ is a box keypoint and $\tilde{\mathbf v}_i$ equals the predicted velocity in the forward pass, with its gradient scaled by one half.
The compact model uses 21 current keypoints, comprising seven canonical points, eight near the corners and six learned offsets.
Causality is defined by sweep.
Exposures can fall on either side of $t$, and the detector waits for the last view of that sweep.

\paragraph{Historical features.}
We cache image pyramids and retrieve observations by elapsed time, with target lags of 0.5, 1, 1.5, 2.2, 3 and 4\,s in the compact configuration.
The available lags depend on the capture rate, buffer size and time since scene start.
We sample previous images using the query motion and the corresponding camera and ego transforms.

\subsection{Refining depth along a ray}
\label{sec:depth}

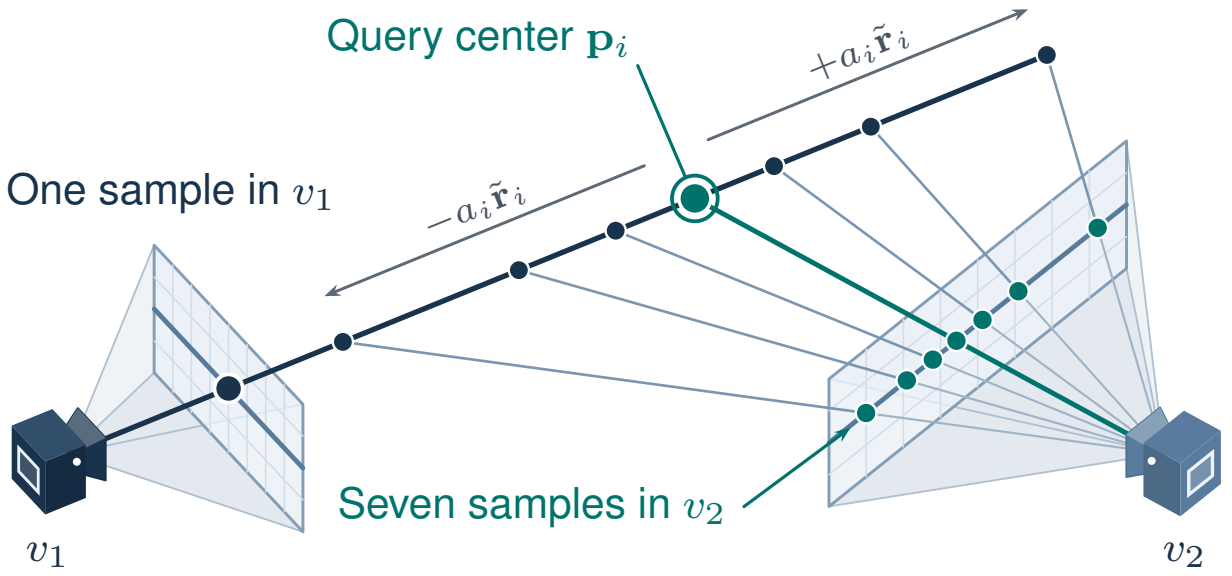
\begin{figure}[t]
  \centering
  \begingroup
  \begin{tikzpicture}[x=1pt,y=1pt,line join=round,line cap=round,
    every node/.style={font=\sffamily\footnotesize,text=archInk,inner sep=1pt}]
    \coordinate (A) at (14,19);
    \coordinate (B) at (220,19);
    \coordinate (X) at (198,94);
    \coordinate (L) at (30,46.2);
    \coordinate (R) at (58,16.26);
    \coordinate (U) at (157,21.02);
    \coordinate (V) at (213,65.82);
    \foreach \t [count=\k] in {-1,-.5,-.225,0,.225,.5,1}{
      \pgfmathsetmacro{\fracpos}{.64+.36*\t}
      \coordinate (p\k) at ($(A)!\fracpos!(X)$);
      \coordinate (s\k) at (intersection of U--V and B--p\k);
    }
    \coordinate (ref) at (intersection of L--R and A--X);
    \foreach \cam/\l/\r/\tone in {A/L/R/archSteel,B/U/V/archSteel}{
      \fill[\tone!9] (\cam) -- ($(\l)+(0,12)$) -- ($(\r)+(0,12)$) -- cycle;
      \fill[\tone!17] (\cam) -- ($(\l)+(0,-12)$) -- ($(\r)+(0,-12)$) -- cycle;
      \foreach \endpt in {\l,\r}{
        \draw[\tone!48,line width=.35pt] ($(\endpt)+(0,-12)$) -- (\cam) -- ($(\endpt)+(0,12)$);
      }
      \draw[fill=archIce,fill opacity=.80,draw=\tone!75,line width=.55pt]
       ($(\l)+(0,-12)$) -- ($(\l)+(0,12)$) -- ($(\r)+(0,12)$) -- ($(\r)+(0,-12)$) -- cycle;
      \foreach \s in {.125,.25,...,.875}{
        \draw[\tone!26,line width=.3pt] ($(\l)!\s!(\r)+(0,-12)$) -- ($(\l)!\s!(\r)+(0,12)$);
      }
      \foreach \z in {-6,6}{
        \draw[\tone!26,line width=.3pt] ($(\l)+(0,\z)$) -- ($(\r)+(0,\z)$);
      }
      \draw[\tone!98!archInk,line width=.9pt] (\l) -- (\r);
    }
    \foreach \k in {1,...,7}{
      \draw[archSteel!80,line width=.5pt] (p\k) -- (s\k);
      \draw[archSteel!58,line width=.4pt] (s\k) -- (B);
    }
    \draw[ctTeal,line width=.93pt] (p4) -- (B);
    \draw[archInk,line width=1pt] (A) -- (X);
    \foreach \k in {1,...,7}{
      \filldraw[fill=archInk,draw=white,line width=.45pt] (p\k) circle[radius=1.9pt];
      \filldraw[fill=ctTeal,draw=white,line width=.45pt] (s\k) circle[radius=1.95pt];
    }
    \filldraw[fill=archInk,draw=white,line width=.7pt] (ref) circle[radius=2.65pt];
    \filldraw[fill=ctTeal,draw=white,line width=.65pt] (p4) circle[radius=3pt];
    \draw[ctTeal,line width=.72pt] (p4) circle[radius=4.3pt];
    \foreach \cam/\mirror/\angle/\tone in {A/1/31.70/archInk,B/-1/39.50/archSteel}{
      \begin{scope}[shift={(\cam)},xscale=\mirror]
      \begin{scope}[x={({cos(\angle)*1pt},{.66*sin(\angle)*1pt})},y={({-sin(\angle)*1pt},{.66*cos(\angle)*1pt})},z={(0pt,1pt)}]
        \filldraw[fill=\tone,draw=\tone!90!black,line width=.35pt] (0,-3,-2) -- (5,-5,-4) -- (5,-5,4) -- (5,5,4) -- (0,3,2) -- cycle;
        \fill[\tone!72] (0,-3,2) -- (5,-5,4) -- (5,5,4) -- (0,3,2) -- cycle;
        \fill[\tone!85!black] (-9,-6,-5) -- (0,-6,-5) -- (0,-6,5) -- (-9,-6,5) -- cycle;
        \fill[\tone!62!archSteel] (-9,-6,5) -- (0,-6,5) -- (0,6,5) -- (-9,6,5) -- cycle;
        \fill[\tone] (-9,-6,-5) -- (-9,6,-5) -- (-9,6,5) -- (-9,-6,5) -- cycle;
        \fill[archIce!86] (-9,-4,-2.6) -- (-9,4,-2.6) -- (-9,4,2.6) -- (-9,-4,2.6) -- cycle;
        \fill[\tone!84] (-9,-3,-1.8) -- (-9,3,-1.8) -- (-9,3,1.8) -- (-9,-3,1.8) -- cycle;
        \fill[white] (-2,-6,2.5) circle[radius=.75pt];
      \end{scope}
      \end{scope}
    }
    \node at (10,0) {$v_1$};
    \node at (224,0) {$v_2$};
    \foreach \tip/\d in {1/-1,7/1}{
      \draw[ctSlate!88,line width=.56pt,-{Stealth[length=3pt]}]
        ($(p4)+(-3.5+6*\d,8.6+2.45*\d)$) --
        node[above,sloped,font=\sffamily\scriptsize,text=ctSlate,inner sep=1.6pt]
        {$\ifnum\d<0 -\else +\fi a_i\tilde{\mathbf r}_i$} ($(p\tip)+(-3.5,8.6)$);
    }
    \node[text=ctTeal,anchor=east] (query) at (121,97) {Query center $\mathbf p_i$};
    \draw[ctTeal,line width=.6pt] (query.south east) -- ($(p4)+(-1.86,4.2)$);
    \node[anchor=west] at (1,68) {One sample in $v_1$};
    \node[text=ctTeal,anchor=east] (seven) at (139,9) {Seven samples in $v_2$};
    \draw[ctTeal,line width=.6pt,-{Stealth[length=3pt]}] (141,9) -- (161.1,23.9);
  \end{tikzpicture}
  \endgroup
  \caption{\textbf{One ray seen from two cameras.}
    The seven hypotheses around $\mathbf p_i$ share a projection in $v_1$.
    A lateral baseline can separate their projections in $v_2$ even in a stationary scene.
    We compute cosine similarities $c_{ik}$ between the reference and each valid bilinear sample in $v_2$. The span is enlarged for clarity.}
  \label{fig:stereo}
\end{figure}

When the vehicle and target are stationary, temporal motion supplies no parallax.
Overlapping cameras can still provide a spatial baseline (\cref{fig:stereo}).
Layers 3--5 use this baseline to predict a correction in horizontal meters, the units used for center matching.

\paragraph{Reference ray.}
We rank views in which the box center projects inside the image by distance from the nearest image border in normalized coordinates.
Let $v_1$ be the most central view and $\mathbf o_{v_1}$ its optical center.
The ray to the exposure-adjusted center and its horizontal length are
\begin{equation}
\begin{aligned}
  \mathbf r_i&=\mathbf p_i+(t_{v_1}-t)[\mathbf v_i^\top,0]^\top-\mathbf o_{v_1},\\
  R_i&=\|\mathbf r_{i,xy}\|_2,\qquad
  \tilde{\mathbf r}_i=\mathbf r_i/R_i.
\end{aligned}
\label{eq:hnorm_ray}
\end{equation}
We apply the correction only when the center is visible, the ray is finite and $R_i>0.5$\,m.
Otherwise its displacement is zero.
For valid rays, moving along $\tilde{\mathbf r}_i$ by one unit changes horizontal position by one meter before spatial clipping.

\paragraph{Cross-view evidence.}
If a second view $v_2$ is available, we compare the first 64 channels of $P_3$ at the center in $v_1$ with features at seven projected positions in $v_2$.
The reference-time sample points are
\begin{equation}
\begin{aligned}
 \mathbf x_{ik}&=\mathbf p_i+a_i\tau_k\tilde{\mathbf r}_i,\qquad
 a_i=\operatorname{clip}(0.06 R_i,0.4,3.0),\\
 \tau_k&\in\{0,\pm0.225,\pm0.5,\pm1\}.
\end{aligned}
\label{eq:taps}
\end{equation}
We project each point at $t_{v_2}$ using \cref{eq:projection} and bilinearly sample normalized descriptors to compute cosine similarities $c_{ik}$.
Invalid samples receive zero.
With a single visible view all seven similarities and the overlap flag are zero, leaving the query and range available for monocular correction.

\paragraph{Displacement.}
A two-layer perceptron receives $\mathbf q_i$, the seven similarities, the overlap flag and $\operatorname{clip}(R_i/60,0,5)$.
It predicts softmax probabilities $\pi_{ij}$ over 17 displacements $b_j=j/2$\,m, $j=-8,\ldots,8$.
For a valid ray the update is
\begin{equation}
\begin{aligned}
  \Delta r_i&=\sum_{j=1}^8(\pi_{ij}-\pi_{i,-j})\,b_j,\\
  \mathbf p'_i&=\operatorname{clip}_{\mathcal B}
       (\mathbf p_i+\Delta r_i\tilde{\mathbf r}_i),
\end{aligned}
\label{eq:depth}
\end{equation}
where $\mathcal B$ is the configured spatial domain.
The last linear layer starts at zero, so opposite bins cancel at initialization.
Training uses the horizontal projection of the ground-truth residual onto the ray (Supplement~\S B).

\subsection{Ranking boxes before selection}
\label{sec:ranking}

\paragraph{Candidate scores.}
Once the decoder fixes the box coordinates, two decisions remain.
Which query--class pairs enter the limited candidate set, and in what order should they compete during suppression?
We first define the score used to train the match head, then give the two inference scores in \cref{eq:admit}.
Let $p_{ic}$ be the sigmoid classification score for query $i$ and class $c$, and $Q_i$ the mean of four sigmoid localization-quality scores.
The base score for training the ranking head is
\begin{equation}
  s^0_{ic}=p_{ic}Q_i^{0.55}.
  \label{eq:base}
\end{equation}
The head receives $\mathbf q_i$ and a detached 22-dimensional descriptor $\mathbf g_i$.
It summarizes class confidence, size, range, relative yaw, motion, distances to competing same-class boxes, local score peaks and evidence of a higher-scoring box closer to the ego vehicle along the same direction (Supplement~\S C).
Two linear layers with a 128-dimensional hidden layer predict logits $o_{icr}$ for each class and radius $r\in\mathcal R=\{0.5,1,2,4\}$\,m.
We form
\begin{equation}
\begin{aligned}
  \bar p_{ic}&=\max\!\left(10^{-5},\tfrac14
                 \sum_{r\in\mathcal R}\sigma(o_{icr})\right),\\
  s_{ic}&=s^0_{ic}\bar p_{ic}^{\,0.45}.
\end{aligned}
  \label{eq:score}
\end{equation}
With a zero-initialized output layer every pair starts with the same multiplier, preserving the initial ordering.
The two linear layers cost 0.0234\,GMACs at $N=576$ and 0.0366\,GMACs at $N=900$.
Constructing the neighborhood descriptors separately requires pairwise distances and directional similarities, which scale quadratically with $N$ (Supplement~\S E).

\paragraph{Order-dependent targets.}
For each class and radius separately, we traverse all queries in descending order of detached $s_{ic}$.
A query gets a positive target if it can claim a remaining ground truth of this class at horizontal distance strictly less than $r$.
It claims the closest such object.
All other targets are zero.

Consider the isolated pair in \cref{fig:selection}, using 0.48 and 0.56 as base scores.
When B is visited first, the mean targets for A and B are $1/4$ and $3/4$.
For positive base scores, A overtakes B in \cref{eq:score} exactly when
\begin{equation}
 \frac{\bar p_A}{\bar p_B}>
 \left(\frac{s^0_B}{s^0_A}\right)^{1/0.45}\approx1.41.
 \label{eq:swap}
\end{equation}
Even matching the current mean targets exactly would give a ratio of $1/3$.
Visiting A first instead yields targets of one for A and zero for B.
Greedy supervision therefore does not guarantee correction of a reversed pair.
This example motivates a separate assignment-based training signal (\cref{sec:training}).

\paragraph{Training the head.}
We combine weighted binary cross-entropy with a pairwise term for each positive $i$ and up to 48 highest-scoring negatives $j$ for the same class and radius,
\begin{equation}
 \ell_{ijc}=\operatorname{softplus}\big(8(0.06-s_{ic}+s_{jc})\big).
 \label{eq:pair}
\end{equation}
The loss weights are 1.20 for cross-entropy and 0.90 for the pairwise term.
In the latter, $s^0$ is detached.
Gradients flow through $\bar p$ to the match head and query features.

\paragraph{Visibility and final ordering.}
An optional branch estimates how much foreground geometry lies in front of a candidate.
For the 256 queries with the highest peak classification scores, we construct three oriented surface Gaussians per query and lift 64 additional image locations per view.
We compute front transmittance~\cite{kerbl20233dgs} in the primary view, excluding Gaussians $\mathcal G_i$ owned by query $i$,
\begin{equation}
  T_i=\prod_{g\notin\mathcal G_i\,:\,d_g<d_i-0.55\,\mathrm{m}}
           (1-w_{ig}).
  \label{eq:transmittance}
\end{equation}
Here $d$ denotes camera depth and $w_{ig}$ the projected opacity at the query pixel.
A two-layer Transformer predicts $G_i$ from visibility, depth residuals and pairwise geometry.
Its own Hungarian matches supervise ranking against hard negatives (Supplement~\S B).
In the cached evaluation $G_i=0.5$ outside this subset.
We set $G_i=1$ when the branch is absent.
We disable the box residuals from this branch.
Thus visibility can change the order of admitted boxes while the ray correction in \cref{eq:depth} changes their coordinates.

\paragraph{Two decisions at inference.}
The single-pass \texttt{Raw} protocol ranks all $N\times C$ query--class pairs, allowing one query to appear with several labels.
It uses different scores for admission and final ordering,
\begin{equation}
\begin{aligned}
  A_{ic}&=p_{ic}\bar p_{ic}^{\,0.45} &&\text{(admit 300)},\\
  F_{ic}&=A_{ic}Q_i^{0.55}G_i^{0.45} &&\text{(resort)}.
\end{aligned}
\label{eq:admit}
\end{equation}
Per-class circular BEV NMS then uses $F$.
Removing the match factor from both decisions gives the baseline in \cref{tab:ablations}.
The threshold in \cref{eq:swap} uses the ratio of classification scores for admission and the ratio of $s^0 G^{0.45}$ for final ordering.
A change in either decision can alter the evaluated detections.

\subsection{Training signals and persistent identity}
\label{sec:training}

\paragraph{One-to-one assignment and duplicate penalties.}
Each joint layer assigns queries to ground truth by Hungarian matching using classification, geometry, motion and available instance history.
The compact detector trains the assigned query to outscore the strongest unmatched competitor within 2.5\,m of its predicted center.
A ViT-L teacher supplies soft targets for YOLO26 students through a separate same-class Hungarian match within 2.2\,m of ground truth.
For teacher-confirmed objects, layers 3--5 also penalize the strongest unmatched competitor within 2.5\,m of the ground-truth center.
Both losses train classification and localization quality independently of the greedy traversal.

\paragraph{Auxiliary supervision.}
The \nusc models use projected LiDAR depth and surface-to-center thickness targets.
A separate multi-sweep LiDAR pillar teacher supervises features and queries, including in the compact ranking experiment.
A training-only world model predicts future occupancy and trajectories~\cite{li2025law}.
These auxiliary tasks use training data and are removed at inference.
Supplement~\S C gives the training recipe and details of the teacher losses.

\paragraph{Persistent queries.}
The detector chooses the queries to keep for the next sweep before applying the match head.
The match score can therefore change the current detections while leaving the set of persistent queries unchanged.
We compare a standard memory bank with a policy that prioritizes active tracks over nearby new proposals.
A decayed previous confidence lets a temporarily unobserved track persist while its center advances under ego motion and estimated velocity.
An optional seed mask downweights fresh proposals near active tracks.
These operations introduce no learned layers, but changing the memory alters later queries and their boxes.
For example, when a car reappears after an occlusion, a fresh proposal may localize it better than the extrapolated query.
The modified bank uses gated Hungarian matching to transfer IDs from coasting tracks to compatible unassigned queries.
An ID can therefore persist across changes of query slot.
At the output, a suppressed query can also pass an ID to the winning box if the winner lacks one (Supplement~\S D).
We compare these detector-managed IDs with an external online association step based on motion and an optional 64-dimensional identity embedding.

\section{Experiments}
\label{sec:experiments}

\begin{table}[t]
  \centering
  \caption{\textbf{Two interventions on \nusc validation.}
    In A, each pair uses the same cached queries from one YOLO26l fine-tuning run ($288\times768$).
    We omit or include the match factor at both stages of \cref{eq:admit}.
    In B, each row compares standard and modified memory at fixed detector weights.
    Memory can change the candidates.
    Neither comparison uses fusion, a post-hoc calibrator or test-time augmentation.}
  \label{tab:ablations}
  \footnotesize
  \setlength{\tabcolsep}{2pt}
  \begin{tabular*}{\columnwidth}{@{\extracolsep{\fill}}lrrrr@{}}
    \toprule
    \multicolumn{5}{@{}l}{\emph{A. Match scores at fixed candidate coordinates}} \\
    Fine-tuning & mAP & NDS & mATE & mAVE \\
    \midrule
    6 epochs, off & 47.30 & 58.24 & 0.529 & 0.207 \\
    6 epochs, on & \textbf{48.41} & \textbf{58.80} & 0.528 & 0.209 \\
    \addlinespace
    12 epochs, off & 48.76 & 59.49 & 0.508 & 0.204 \\
    12 epochs, on & \textbf{49.86} & \textbf{60.03} & 0.508 & 0.207 \\
    \midrule
    \multicolumn{5}{@{}l}{\emph{B. Track priority and coasting at fixed weights}} \\
    & \multicolumn{2}{c}{mAP} & \multicolumn{2}{c}{NDS} \\
    \cmidrule(lr){2-3}\cmidrule(lr){4-5}
    Backbone and size & Std. & New & Std. & New \\
    \midrule
    YOLO26m $288\times640$ & 46.09 & \textbf{46.65} & 57.06 & \textbf{57.50} \\
    YOLO26l $256\times704$ & 49.68 & \textbf{50.48} & 60.00 & \textbf{60.47} \\
    YOLO26l $288\times768$ & 50.31 & \textbf{51.02} & 60.32 & \textbf{60.89} \\
    YOLO26l $512\times1408$ & 51.78 & \textbf{52.03} & 61.34 & \textbf{61.47} \\
    \bottomrule
  \end{tabular*}
\end{table}

\begin{figure}[t]
  \centering
  \begingroup
  \begin{tikzpicture}[x=32pt,y=12pt,font=\sffamily\footnotesize,
    early/.style={draw=archInk,fill=white,line width=0.85pt},
    late/.style={draw=ctTeal,fill=ctTeal,line width=0.45pt}]
    \draw[early] (-1.09,11.45) circle[radius=1.95pt];
    \node[anchor=west,inner xsep=5pt,text=archInk] at (-1.09,11.45) {6 epochs};
    \draw[late] (1.72,11.45) ++(-1.9pt,-1.9pt) rectangle ++(3.8pt,3.8pt);
    \node[anchor=west,inner xsep=5pt,text=archInk] at (1.72,11.45) {12 epochs};
    \draw[ctSlate,line width=.55pt] (-2.76,10.75) -- (4.42,10.75);
    \foreach \t in {0,1,2,3,4}{
      \draw[ctSlate!22,line width=.4pt] (\t,.55) -- (\t,10.55);
      \node[anchor=north,text=ctSlate,inner sep=2pt] at (\t,.45) {\t};
    }
    \draw[ctSlate,line width=.6pt] (0,.55) -- (0,10.55);
    \foreach \category/\six/\twelve [count=\idx from 1] in {
      Pedestrian/4.34/3.86,
      Motorcycle/1.77/1.60,
      Traffic cone/1.25/1.14,
      Barrier/1.09/1.15,
      Bicycle/0.77/0.99,
      Car/0.81/0.73,
      Bus/0.71/0.69,
      Truck/0.32/0.43,
      Construction/0.25/0.22,
      Trailer/-0.18/0.22}{
      \pgfmathsetmacro{\yy}{11-\idx}
      \node[anchor=east,inner xsep=0pt,text=archInk] at (-.47,\yy) {\category};
      \draw[archInk!40,line width=.55pt] (0,{\yy+.19}) -- (\six,{\yy+.19});
      \draw[ctTeal!46,line width=.55pt] (0,{\yy-.19}) -- (\twelve,{\yy-.19});
      \draw[early] (\six,{\yy+.19}) circle[radius=1.95pt];
      \draw[late] (\twelve,{\yy-.19}) ++(-1.9pt,-1.9pt) rectangle ++(3.8pt,3.8pt);
    }
    \draw[ctSlate,line width=.55pt] (-2.76,.55) -- (4.42,.55);
    \node[text=ctSlate,inner sep=0pt] at (2,-.98) {Change in AP (percentage points)};
  \end{tikzpicture}
  \endgroup
  \caption{\textbf{Which classes benefit from rescoring?}
    Each marker shows AP with the match factor minus AP without it, using the same cached candidates.
    Pedestrians gain the most at both checkpoints.
    Trailer AP falls at epoch 6 and rises at epoch 12.}
  \label{fig:classgain}
\end{figure}
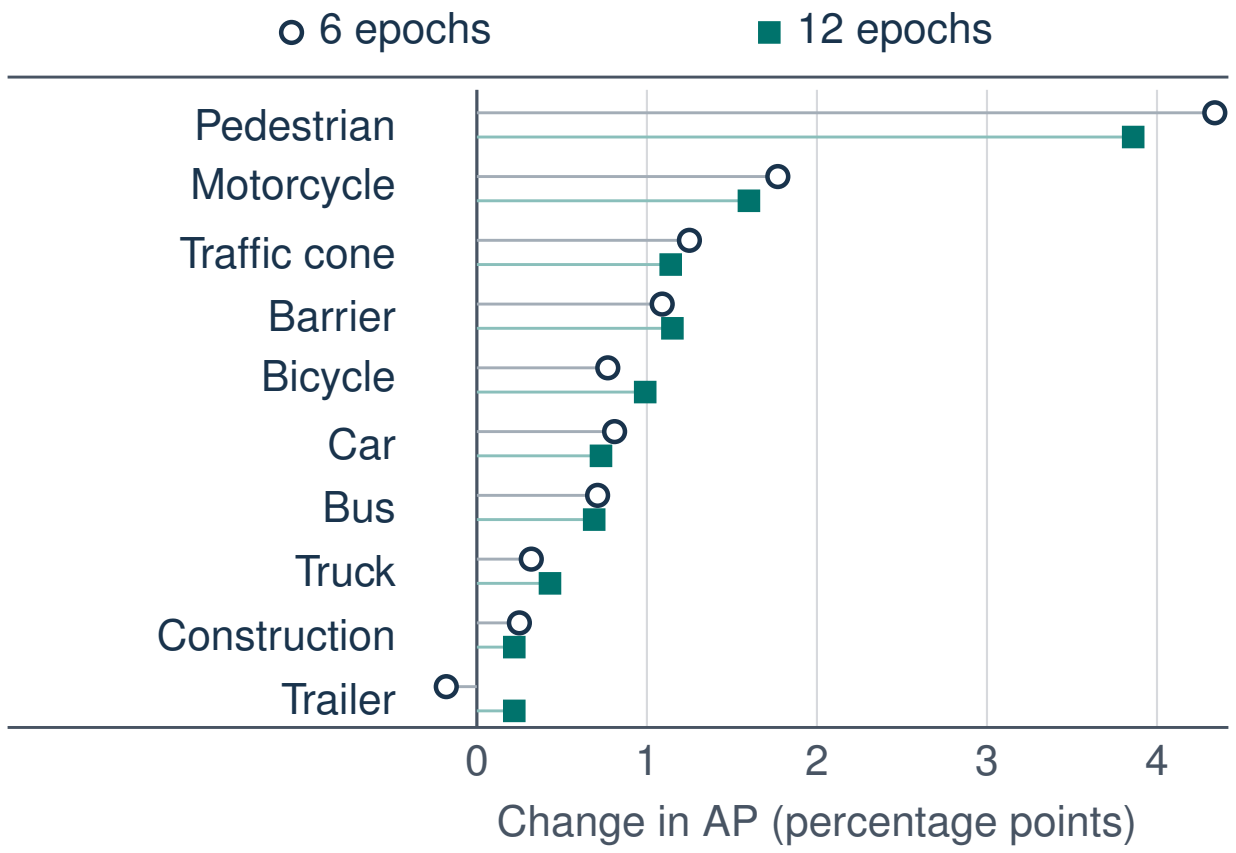

\paragraph{Evaluation.}
We use the \nusc~\cite{caesar2020nuscenes} training split (700 scenes), validation split (150 scenes, 6,019 keyframes) and detection test server (150 scenes, 6,008 keyframes).
For detection we report mean average precision (mAP), the \nusc detection score (NDS) and its five true-positive errors.
For tracking we report average multi-object tracking accuracy (AMOTA), identity switches (IDS) and related metrics.
We express AP, NDS, AMOTA and MOTA on a 0--100 scale and their differences in percentage points.

\begin{table*}[t]
  \centering
  \caption{\textbf{Camera-based 3D detection on \nusc validation.}
    We train on 700 scenes and use LiDAR only for supervision.
    IN-1K, nuImg, DAv2 and KD denote ImageNet-1K, nuImages, Depth Anything V2 and ViT-L distillation.
    $^*$ marks additional perspective pretraining and class-balanced sampling or augmentation.
    Epochs cover the listed stages, with $^\dagger$ denoting fine-tuning from a prior detector.
    The \texttt{PP} and \texttt{PP+TTA} rows use the standard-memory references in \cref{tab:ablations}B.
    The latter mode adds a second stream.
    GMACs are per sweep, with analytical estimates for other methods ($\sim$, Supplement~\S E).
    Dashes indicate unavailable or inapplicable entries.
    Bold marks the best reported metric in each resolution or backbone group across modes.}
  \label{tab:nuscenes_det}
  \scriptsize
  \setlength{\tabcolsep}{1.6pt}
  \begin{tabular*}{\textwidth}{@{\extracolsep{\fill}}llllrlrrrrrrrr@{}}
    \toprule
    Method & Backbone & Init./KD & Size & Ep. & Mode & GMACs & mAP & NDS & mATE & mASE & mAOE & mAVE & mAAE \\
    \midrule
    \multicolumn{14}{@{}l}{\emph{Low-resolution surround view ($256\times704$ to $288\times768$)}} \\
    PETRv2~\cite{liu2023petrv2} & R50 & IN-1K & $256\times704$ & 24 & -- & $\sim\!145$ & 34.9 & 45.6 & 0.700 & 0.275 & 0.580 & 0.437 & 0.187 \\
    SOLOFusion~\cite{park2023solofusion} & R50 & IN-1K & $256\times704$ & CBGS-eq & -- & $\sim\!200$ & 42.7 & 53.4 & 0.567 & 0.274 & 0.511 & 0.252 & 0.188 \\
    StreamPETR~\cite{wang2023streampetr} & R50 & IN-1K & $256\times704$ & 60 & -- & $\sim\!125$ & 43.2 & 54.0 & 0.581 & 0.272 & 0.413 & 0.295 & 0.195 \\
    SparseBEV~\cite{liu2023sparsebev} & R50 & nuImg & $256\times704$ & 36 & -- & $\sim\!195$ & 44.8 & 55.8 & 0.581 & 0.271 & 0.373 & 0.247 & 0.190 \\
    RayDN~\cite{liu2024raydn} & R50 & nuImg & $256\times704$ & 60 & -- & $\sim\!110$ & 46.9 & 56.3 & 0.579 & 0.264 & 0.433 & 0.256 & 0.187 \\
    Sparse4Dv3~\cite{lin2023sparse4dv3} & R50 & IN-1K & $256\times704$ & 100 & -- & $\sim\!180$ & 46.9 & 56.1 & 0.553 & 0.274 & 0.476 & 0.227 & 0.200 \\
    GeoBEV~\cite{zhang2024geobev} & R50 & nuImg$^*$ & $256\times704$ & 20 & -- & $\sim\!490$ & 47.9 & 57.5 & 0.496 & 0.261 & 0.438 & 0.236 & 0.216 \\
    \textbf{\methodname} & YOLO26m & COCO+KD & $288\times640$ & 24 & \texttt{Raw} & 136.0 & 46.65 & 57.50 & 0.552 & 0.267 & 0.360 & 0.227 & 0.178 \\
    \textbf{\methodname (SWA)} & YOLO26m & COCO+KD & $288\times640$ & 24+6 & \texttt{Raw} & 136.0 & 46.97 & 57.72 & 0.551 & 0.267 & 0.360 & 0.226 & 0.173 \\
    \textbf{\methodname (SWA)} & YOLO26l & COCO+KD & $256\times704$ & 36+6 & \texttt{Raw} & 158.3 & 50.48 & 60.47 & 0.511 & 0.264 & \textbf{0.307} & 0.220 & 0.175 \\
    \textbf{\methodname (SWA)} & YOLO26l & COCO+KD & $288\times672$ & 36+6 & \texttt{Raw} & 168.4 & 50.46 & 60.46 & 0.505 & 0.261 & 0.320 & 0.220 & 0.172 \\
    \textbf{\methodname} & YOLO26l & COCO+KD & $288\times768$ & +12$^\dagger$ & \texttt{Raw} & 189.1 & 49.86 & 60.03 & 0.508 & \textbf{0.260} & 0.335 & \textbf{0.207} & 0.180 \\
    \textbf{\methodname} & YOLO26l & COCO+KD & $288\times768$ & blend & \texttt{Raw} & 189.1 & 51.02 & 60.89 & \textbf{0.490} & 0.263 & 0.316 & 0.220 & 0.173 \\
    \textbf{\methodname} & YOLO26l & COCO+KD & $288\times768$ & blend & \texttt{PP} & 189.1 & 51.41 & 60.72 & 0.500 & 0.263 & 0.334 & 0.227 & 0.175 \\
    \textbf{\methodname} & YOLO26l & COCO+KD & $288\times768$ & blend & \texttt{PP+TTA} & $2\times189.1$ & \textbf{52.11} & \textbf{61.13} & 0.501 & 0.262 & 0.338 & 0.221 & \textbf{0.170} \\
    \midrule
    \multicolumn{14}{@{}l}{\emph{High-resolution surround view ($512\times1408$)}} \\
    SOLOFusion~\cite{park2023solofusion} & R101 & IN-1K & $512\times1408$ & CBGS-eq & -- & $\sim\!970\text{--}1120$ & 48.3 & 58.2 & 0.503 & 0.264 & 0.381 & 0.246 & 0.207 \\
    Sparse4Dv2~\cite{lin2023sparse4dv2} & R101 & IN-1K & $512\times1408$ & 100 & -- & $\sim\!940$ & 48.5 & 58.0 & 0.555 & 0.272 & 0.367 & 0.256 & 0.182 \\
    SparseBEV~\cite{liu2023sparsebev} & R101 & nuImg & $512\times1408$ & 24 & -- & $\sim\!1020$ & 50.1 & 59.2 & 0.562 & 0.265 & 0.321 & 0.243 & 0.195 \\
    StreamPETR~\cite{wang2023streampetr} & R101 & nuImg & $512\times1408$ & 60 & -- & $\sim\!780$ & 50.4 & 59.2 & 0.569 & 0.262 & 0.315 & 0.257 & 0.199 \\
    Far3D~\cite{jiang2024far3d} & R101 & nuImg & $512\times1408$ & 60 & -- & $\sim\!1050$ & 51.0 & 59.4 & 0.551 & 0.258 & 0.372 & 0.238 & 0.195 \\
    RayDN~\cite{liu2024raydn} & R101 & nuImg & $512\times1408$ & 60 & -- & $\sim\!760$ & 51.8 & 60.4 & 0.541 & 0.260 & 0.315 & 0.236 & 0.200 \\
    GeoBEV~\cite{zhang2024geobev} & R101 & nuImg$^*$ & $512\times1408$ & 20 & -- & $\sim\!1490$ & 52.6 & 61.5 & \textbf{0.458} & \textbf{0.254} & 0.318 & 0.238 & 0.207 \\
    Sparse4Dv3~\cite{lin2023sparse4dv3} & R101 & nuImg & $512\times1408$ & 100 & -- & $\sim\!950$ & 53.7 & 62.3 & 0.511 & 0.255 & 0.306 & \textbf{0.194} & 0.192 \\
    \textbf{\methodname (SWA)} & YOLO26l & COCO+KD & $512\times1408$ & 12+6 & \texttt{Raw} & 522 & 52.03 & 61.47 & 0.499 & 0.264 & 0.310 & 0.207 & 0.174 \\
    \textbf{\methodname (SWA)} & YOLO26l & COCO+KD & $512\times1408$ & 12+12 & \texttt{Raw} & 522 & 52.13 & 61.63 & 0.506 & 0.261 & \textbf{0.293} & 0.217 & \textbf{0.166} \\
    \textbf{\methodname (SWA)} & YOLO26l & COCO+KD & $512\times1408$ & +6$^\dagger$ & \texttt{Raw} & 522 & 53.02 & 62.25 & 0.493 & 0.260 & 0.302 & 0.199 & 0.171 \\
    \textbf{\methodname (SWA)} & YOLO26l & COCO+KD & $512\times1408$ & 12+6 & \texttt{PP} & 522 & 52.92 & 61.61 & 0.507 & 0.265 & 0.315 & 0.225 & 0.172 \\
    \textbf{\methodname (SWA)} & YOLO26l & COCO+KD & $512\times1408$ & 12+6 & \texttt{PP+TTA} & $2\times522$ & \textbf{53.77} & \textbf{62.37} & 0.498 & 0.263 & 0.303 & 0.219 & 0.169 \\
    \midrule
    \multicolumn{14}{@{}l}{\emph{ViT-L with two different initializations for the final stage (single-run \texttt{Raw})}} \\
    \textbf{\methodname (SWA)} & ViT-L & DAv2 & $448\times1344$ & 24+6 & \texttt{Raw} & -- & 59.00 & 65.62 & \textbf{0.466} & 0.260 & \textbf{0.243} & \textbf{0.229} & \textbf{0.190} \\
    \textbf{\methodname} & ViT-L & DAv2 & $640\times1600$ & +8$^\dagger$ & \texttt{Raw} & -- & \textbf{59.46} & \textbf{65.84} & 0.467 & \textbf{0.257} & 0.245 & 0.231 & \textbf{0.190} \\
    \bottomrule
  \end{tabular*}
\end{table*}

\paragraph{Temporal scope.}
At inference our detector uses six cameras, with no LiDAR, HD maps or future sweeps.
It can reuse image features and ego poses from several seconds of history.
The \nusc detection challenge specifies approximately 0.5\,s of past sensor data and poses~\cite{nuscenesprotocol}.
We therefore distinguish the test-server scores of this online detector from eligibility for a challenge ranking.

\subsection{Controlled comparisons}
\label{sec:exp_ablation}

\paragraph{What does the match score add?}
We fine-tune a $256\times768$ YOLO26l detector at $288\times768$.
At epochs 6 and 12 of this run we cache all 576 queries per validation frame.
For each checkpoint, we evaluate the same candidates twice, toggling only $\bar p_{ic}^{0.45}$ in both decisions of \cref{eq:admit}.
The coordinates, quality scores $Q$ and Gaussian ranking scores $G$ remain fixed.
Both settings inherit the same training, including the duplicate penalties and match-head supervision.

The learned score improves mAP by 1.11 and 1.10 points and NDS by 0.56 and 0.54 points (\cref{tab:ablations}A).
Pedestrians and motorcycles benefit most (\cref{fig:classgain}).
Pedestrian AP rises by 4.34 and 3.86 points, and motorcycle AP by 1.77 and 1.60.
Even excluding pedestrians, the other nine classes gain 0.75 and 0.80 points on average.
Trailer AP falls by 0.18 points at epoch 6, while all ten classes improve at epoch 12 (Supplement Table~S2).

At epoch 12, mean translation error among matched detections rounds to 0.508\,m in both settings and mean velocity error rises from 0.204 to 0.207\,m/s.
The same box coordinates can therefore yield higher AP with little change in average localization error.
The score can affect admission, ordering and which box survives suppression.
These results measure their joint effect at two checkpoints of one run. They leave run-to-run variability open.

\paragraph{Does calibration still help after selection?}
We keep the neural match score active and fit a separate tree-based calibrator on training scenes.
At fixed admission, it can change the order of the 300 pairs and the outcome of suppression, but cannot recover a pair outside this set.
It adds a further 1.415 and 1.129 mAP at epochs 6 and 12 (Supplement Table~S3).
This gives a second way to improve detection when post-processing is available.

A separate search over a wider pool of 900 pairs also selects the neural score at both checkpoints.
With these calibrated scores fixed, passing 500 pairs to NMS instead of 300 gains about 0.10 mAP at each checkpoint but costs about 0.06 NDS.
Supplement~\S D distinguishes these changes in the output budget from changes in how the calibrator is trained.

\paragraph{Can a different suppression region resolve duplicates?}
A ray-aligned ellipse can group two boxes at different depths.
Their scores still determine which one wins.
We held scores fixed on the $256\times768$ detector and swept elliptical regions over all 6,019 validation frames.
A fast evaluator gave 47.084 mAP for circular suppression and 46.392--47.005 for the ellipses.
Even the best ellipse trailed the circle by 0.079 points.
The standard evaluator gave 46.79 for the circular baseline, so we report this diagnostic separately from \cref{tab:ablations}.

\paragraph{Track priority at fixed weights.}
\Cref{tab:ablations}B changes how the detector prioritizes active tracks and retains temporarily unobserved queries at fixed weights.
This requires no retraining or additional learned layers.
All four configurations improve, by 0.25--0.80 mAP and 0.13--0.57 NDS.
The largest mAP gain occurs at $256\times704$, where YOLO26l rises from 49.68 to 50.48.
Here the memory policy can alter the candidates themselves in subsequent sweeps.

\subsection{Detection on \nusc validation}
\label{sec:exp_det}

\paragraph{Training.}
We fit the detectors in \cref{tab:nuscenes_det} on the 700 training scenes.
YOLO26~\cite{jocher2026yolo} starts from COCO weights and receives additional supervision from ViT-L and multi-sweep LiDAR teachers (\cref{sec:training}).
We initialize ViT-L~\cite{dosovitskiy2021vit} from Depth Anything V2~\cite{yang2024depthanythingv2}.
The table identifies stochastic weight averaging (SWA)~\cite{izmailov2018swa} and blends across training stages.
The published systems differ in pretraining, supervision and temporal history.

\paragraph{Inference and compute.}
\texttt{Raw} uses a single neural pass, the two scores in \cref{eq:admit} and circular NMS.
\texttt{PP} uses one pass with a wider pool of 900 pairs, configurable score thresholds, optional calibration and optional box fusion.
\texttt{PP+TTA} adds a second causal stream of horizontally flipped images.
We estimate neural multiply--adds per sweep for six current views with cached history.
The counts exclude host-side calibration, fusion and NMS.
They do not measure latency (Supplement~\S E).

\paragraph{Single-pass models at low resolution.}
YOLO26m reaches 46.97 mAP and 57.72 NDS at 136.0\,GMACs.
At $256\times704$, YOLO26l reaches 50.48 mAP and 60.47 NDS at 158.3\,GMACs.
Among the ResNet-50 references at this resolution, GeoBEV scores highest at 47.9/57.5, followed in mAP by RayDN (46.9/56.3) and Sparse4Dv3 (46.9/56.1).
This puts YOLO26l ahead of GeoBEV by 2.58 mAP and 2.97 NDS.
Mean orientation error is 0.307\,rad for YOLO26l and 0.438\,rad for GeoBEV.
GeoBEV has lower translation error (0.496 versus 0.511\,m).
At $288\times768$, blended YOLO26l with track priority reaches 51.02/60.89 at 189.1\,GMACs.

\begin{table*}[t]
  \centering
  \caption{\textbf{\nusc detection test-server scores on 6,008 frames.}
    Detector fit gives the split used to train the neural network.
    Among our 700-scene results, $^\ddagger$ marks calibration on predictions from 104 training scenes and 150 validation scenes, with validation samples weighted twice.
    At $512\times1408$, \texttt{Raw} and the calibrated systems use different detector weights.
    The separate 850-scene model uses unlabeled test location frequencies during selection (Supplement~\S D).
    Our streams are causal but can use more history than the detection challenge allows~\cite{nuscenesprotocol}.
    RayDN errors follow~\cite{ye2026pqr3d}.
    Dashes indicate unavailable details.
    Bold marks the best reported metric in each multi-row block.}
  \label{tab:nuscenes_test}
  \scriptsize
  \setlength{\tabcolsep}{1.8pt}
  \begin{tabular*}{\textwidth}{@{\extracolsep{\fill}}lllllrrrrrrrr@{}}
    \toprule
    Method & Backbone & Detector fit & Size & Mode & GMACs & mAP & NDS & mATE & mASE & mAOE & mAVE & mAAE \\
    \midrule
    \multicolumn{13}{@{}l}{\emph{Published compact/mid-tier reference models and our 700-scene YOLO26l detectors}} \\
    PETRv2~\cite{liu2023petrv2} & V2-99 & -- & -- & -- & -- & 50.6 & 59.2 & 0.536 & 0.243 & 0.359 & 0.349 & 0.120 \\
    HoP-BEVFormer~\cite{zong2023hop} & V2-99 & -- & $640\times1600$ & -- & -- & 51.7 & 60.3 & 0.501 & 0.245 & 0.346 & 0.362 & \textbf{0.105} \\
    SOLOFusion~\cite{park2023solofusion} & ConvNeXt-B & -- & $640\times1600$ & -- & -- & 54.0 & 61.9 & 0.453 & 0.257 & 0.376 & 0.276 & 0.148 \\
    FB-BEV~\cite{li2023fbbev} & V2-99 & -- & $640\times1600$ & -- & -- & 53.7 & 62.4 & 0.439 & 0.250 & 0.358 & 0.270 & 0.128 \\
    SparseBEV~\cite{liu2023sparsebev} & V2-99 & \texttt{train+val} & $640\times1600$ & -- & -- & 54.3 & 62.7 & 0.502 & 0.244 & 0.324 & 0.251 & 0.126 \\
    StreamPETR~\cite{wang2023streampetr} & V2-99 & -- & $640\times1600$ & -- & -- & 55.0 & 63.6 & 0.479 & 0.239 & 0.317 & 0.241 & 0.119 \\
    Sparse4Dv2~\cite{lin2023sparse4dv2} & V2-99 & -- & $640\times1600$ & -- & -- & 55.7 & 63.8 & 0.462 & 0.238 & 0.328 & 0.264 & 0.115 \\
    Sparse4Dv3~\cite{lin2023sparse4dv3} & V2-99 & -- & $640\times1600$ & -- & -- & 57.0 & 65.6 & 0.412 & 0.236 & \textbf{0.312} & \textbf{0.210} & 0.117 \\
    GeoBEV~\cite{zhang2024geobev} & V2-99 & -- & $640\times1600$ & -- & -- & \textbf{57.9} & \textbf{66.2} & \textbf{0.369} & \textbf{0.234} & 0.323 & 0.229 & 0.120 \\
    \textbf{\methodname} & YOLO26l & \texttt{train} (700) & $256\times704$ & \texttt{Raw} & 158.3 & 52.15 & 61.69 & 0.451 & 0.249 & 0.370 & 0.253 & 0.116 \\
    \textbf{\methodname} & YOLO26l & \texttt{train} (700) & $256\times704$ & \texttt{PP} & 158.3 & 52.42 & 61.55 & 0.463 & 0.252 & 0.376 & 0.257 & 0.118 \\
    \textbf{\methodname} & YOLO26l & \texttt{train} (700) & $256\times704$ & \texttt{PP+TTA} & $2\times158.3$ & 53.31 & 62.10 & 0.458 & 0.251 & 0.378 & 0.251 & 0.118 \\
    \textbf{\methodname} & YOLO26l & \texttt{train} (700) & $288\times768$ & \texttt{Raw} & 189.1 & 52.78 & 62.25 & 0.443 & 0.249 & 0.367 & 0.245 & 0.111 \\
    \textbf{\methodname} & YOLO26l & \texttt{train} (700)$^\ddagger$ & $288\times768$ & \texttt{PP} & 189.1 & 54.15 & 62.66 & 0.453 & 0.251 & 0.381 & 0.241 & 0.116 \\
    \textbf{\methodname} & YOLO26l & \texttt{train} (700)$^\ddagger$ & $288\times768$ & \texttt{PP+TTA} & $2\times189.1$ & 55.00 & 63.17 & 0.448 & 0.249 & 0.381 & 0.238 & 0.117 \\
    \textbf{\methodname} & YOLO26l & \texttt{train} (700) & $512\times1408$ & \texttt{Raw} & 522.0 & 54.14 & 62.80 & 0.445 & 0.248 & 0.391 & 0.228 & 0.116 \\
    \textbf{\methodname} & YOLO26l & \texttt{train} (700)$^\ddagger$ & $512\times1408$ & \texttt{PP} & 522.0 & 56.20 & 63.54 & 0.451 & 0.249 & 0.401 & 0.233 & 0.121 \\
    \textbf{\methodname} & YOLO26l & \texttt{train} (700)$^\ddagger$ & $512\times1408$ & \texttt{PP+TTA} & $2\times522.0$ & 57.10 & 64.24 & 0.445 & 0.249 & 0.388 & 0.228 & 0.121 \\
    \midrule
    \multicolumn{13}{@{}l}{\emph{Large-backbone models}} \\
    StreamPETR~\cite{wang2023streampetr} & ViT-L & -- & $800\times1600$ & -- & -- & 62.0 & 67.6 & 0.470 & 0.241 & \textbf{0.258} & 0.236 & 0.134 \\
    RayDN~\cite{liu2024raydn} & ViT-L & -- & $800\times1600$ & -- & -- & 63.1 & 68.6 & 0.437 & \textbf{0.235} & 0.283 & 0.220 & \textbf{0.120} \\
    Far3D~\cite{jiang2024far3d} & ViT-L & -- & $1536\times1536$ & -- & -- & \textbf{63.5} & 68.7 & 0.432 & 0.237 & 0.278 & 0.227 & 0.130 \\
    Sparse4Dv3~\cite{lin2023sparse4dv3} & EVA02-L & -- & $640\times1600$ & -- & -- & 63.0 & \textbf{69.4} & \textbf{0.379} & -- & 0.281 & \textbf{0.184} & -- \\
    \textbf{\methodname (SWA)} & ViT-L & \texttt{train} (700) & $448\times1344$ & \texttt{Raw} & -- & 59.46 & 66.43 & 0.422 & 0.247 & 0.291 & 0.245 & 0.126 \\
    \textbf{\methodname (SWA)} & ViT-L & \texttt{train} (700) & $448\times1344$ & \texttt{PP} & -- & 59.52 & 66.56 & 0.418 & 0.246 & 0.285 & 0.245 & 0.126 \\
    \midrule
    \multicolumn{13}{@{}l}{\emph{Separate protocol with unlabeled test location frequencies used for selection}} \\
    \textbf{\methodname} & ViT-L & \texttt{train+val} (850) & $640\times1600$ & \texttt{PP+TTA} & -- & 62.83 & 68.08 & 0.424 & 0.248 & 0.305 & 0.227 & 0.129 \\
    \bottomrule
  \end{tabular*}
\end{table*}

\paragraph{Higher resolution and larger backbones.}
At $512\times1408$, the YOLO26l temporal fine-tune reaches 53.02/62.25 at 522\,GMACs.
This exceeds the ResNet-101 results of StreamPETR (50.4/59.2), Far3D (51.0/59.4), RayDN (51.8/60.4) and GeoBEV (52.6/61.5).
Sparse4Dv3 with ResNet-101 scores 53.7/62.3 at an estimated 950\,GMACs.
With ViT-L, \texttt{Raw} reaches 59.00/65.62 at $448\times1344$ before coasting.
An eight-epoch fine-tune at $640\times1600$ from a separate weight average reaches 59.46/65.84.

\paragraph{Post-processing with matched checkpoints.}
The validation post-processing runs use the standard-memory checkpoints of \cref{tab:ablations}B.
At $288\times768$ the same weight blend gives 50.31/60.32 in \texttt{Raw}, 51.41/60.72 in \texttt{PP} and 52.11/61.13 in \texttt{PP+TTA}.
At $512\times1408$ the corresponding scores are 51.78/61.34, 52.92/61.61 and 53.77/62.37.
Thus the two-stream system gains 1.99 mAP over its own single-pass baseline at twice the neural cost.
The 53.02/62.25 detector above uses a different fine-tuning stage.

\subsection{Detection on the \nusc test server}
\label{sec:exp_test}

\paragraph{Detectors fitted on 700 scenes.}
\Cref{tab:nuscenes_test} separates the data used for detector weights from those used to calibrate scores.
Without a tree calibrator, single-pass YOLO26l reaches 52.15/61.69 at $256\times704$, 52.78/62.25 at $288\times768$ and 54.14/62.80 at $512\times1408$.
The last result exceeds SOLOFusion with ConvNeXt-B (54.0/61.9) by 0.14 mAP and 0.90 NDS.

At $256\times704$, uncalibrated \texttt{PP} gives 52.42/61.55 at the same 158.3\,GMACs as \texttt{Raw}.
The second stream raises the result to 53.31/62.10 at 316.6\,GMACs.
The configurations also differ in admission, fusion settings and output caps (Supplement~\S D).

ViT-L at $448\times1344$ reaches 59.46/66.43 in \texttt{Raw} and 59.52/66.56 in uncalibrated \texttt{PP}.
The single-pass result exceeds the best listed VoV-99 result, GeoBEV at $640\times1600$ (57.9/66.2), by 1.56 mAP and 0.23 NDS.
The listed ViT-L and EVA02-L references at larger input sizes score higher on both metrics.

\paragraph{Additional calibration with validation labels.}
For the $288\times768$ and $512\times1408$ post-processed results, we select a calibrator by five-fold validation and refit it on predictions from 104 training scenes and all 150 validation scenes.
The detector weights still use 700 training scenes.
At $288\times768$, \texttt{PP} and \texttt{PP+TTA} reach 54.15/62.66 and 55.00/63.17.
At $512\times1408$, they reach 56.20/63.54 and 57.10/64.24.
The latter exceeds both StreamPETR (55.0/63.6) and Sparse4Dv2 (55.7/63.8) with VoV-99.
At this resolution we also change the detector weight blend between the \texttt{Raw} and calibrated submissions.

\paragraph{Separate 850-scene experiment.}
Before fine-tuning on all 850 training and validation scenes, we used aggregate location frequencies from the unlabeled test split to select initial weights and post-processing settings.
Location-reweighted validation mAP contributed 30\% of the mAP term in that objective (Supplement~\S D).
We report this protocol separately because selection uses information about the test distribution.
At $640\times1600$ the resulting ViT-L model reaches 62.83/68.08 with \texttt{PP+TTA}.
For context, StreamPETR with ViT-L reports 62.0/67.6 and RayDN with ViT-L reports 63.1/68.6.

\subsection{Online 3D multi-object tracking}
\label{sec:exp_track}

\paragraph{Tracking with the same detector weights.}
At $288\times768$, the standard YOLO26l memory bank and continuity checks give 43.08 AMOTA and 3,356 IDS at a reporting threshold of 0.12 (Supplement Table~S4).
At 0.09, external online association gives 49.23 AMOTA and 927 IDS.
At the same 0.09 threshold, the detector reaches 50.49 AMOTA and 653 IDS using track priority, seed masking, coasting and internal ID reassignment.
The 80.5\% reduction in switches from the standard bank includes changes to memory, output filtering and the reporting threshold.

\paragraph{Appearance and identity.}
A system can switch identities less often even as AMOTA falls.
For an intermediate ViT-L checkpoint, we held predictions, class thresholds and BEV NMS fixed.
Both runs emitted 137,228 boxes.
Enabling appearance-based relinking changed which tracks could be matched and the cost of a match.
It reduced IDS from 848 to 813 while AMOTA fell from 58.64 to 58.14.

\paragraph{Scaling online tracking.}
With distance-adaptive memory and a 0.09 reporting threshold, YOLO26l reaches 50.55, 50.54 and 53.97 AMOTA at the three increasing resolutions in Supplement Table~S4.
A separate three-run ViT-L weight average reaches 60.14 AMOTA, 0.941\,m AMOTP and 52.46 MOTA without an external tracker.
Sparse4Dv3 with ResNet-101 reports 56.70 AMOTA, 1.027\,m AMOTP and 51.50 MOTA, with fewer ID switches (557 versus 939).

\subsection{Supervised transfer to longer ranges}
\label{sec:exp_longrange}

Sparse queries let us extend the spatial domain without allocating a larger dense 3D grid.
Decoder cost still depends on the number of queries and the features sampled per query.
We initialize from \nusc, fine-tune on the target dataset and evaluate a single stream without fusion, calibration or augmentation (\cref{fig:transfer}, Supplement Table~S5).

\begin{figure}[t]
  \centering
  \begin{tikzpicture}[x=1pt,y=1pt,text=archInk,font=\sffamily\footnotesize,
    val/.style={anchor=east,inner sep=0pt},
    lab/.style={anchor=west,inner sep=0pt}]
    \node[lab] at (0,119) {Distance};
    \node[val] at (83,119) {YOLO26l};
    \node[val] at (115,119) {ViT-L};
    \node[inner sep=0pt] at (176,119) {$\Delta$ mAP (ViT-L $-$ YOLO26l)};
    \draw[ctSlate,line width=.55pt] (0,111) -- (229,111);
    \node[lab,font=\sffamily\bfseries\footnotesize] at (0,102) {Argoverse 2};
    \node[lab,font=\sffamily\bfseries\footnotesize] at (0,72) {TruckDrive};
    \draw[ctSlate!40] (0,81) -- (229,81);
    \draw[ctSlate] (148,83) -- (148,97);
    \draw[ctSlate] (148,7) -- (148,65);
    \foreach \dist/\smallap/\largeap/\yy in {
      0--150/21.3/27.6/90,
      0--250/29.96/33.29/58,
      0--50/60.22/66.85/42,
      50--150/23.60/26.15/27,
      150--250/3.32/2.26/12}{
      \node[lab] at (0,\yy) {\dist\,m};
      \node[val] at (83,\yy) {\smallap};
      \node[val] at (115,\yy) {\largeap};
      \pgfmathsetmacro{\diffap}{\largeap-\smallap}
      \pgfmathsetmacro{\endbar}{148+7.6*\diffap}
      \ifdim\diffap pt<0pt
        \fill[ctCoral] (148,\yy-2.6) rectangle (\endbar,\yy+2.6);
        \node[lab,text=ctCoral] at (152,\yy)
          {$\pgfmathprintnumber[fixed,precision=2]{\diffap}$};
      \else
        \fill[ctTeal] (148,\yy-2.6) rectangle (\endbar,\yy+2.6);
        \node[lab,text=ctTeal] at (\endbar+3,\yy)
          {$+\pgfmathprintnumber[fixed,precision=2]{\diffap}$};
      \fi
    }
    \draw[ctSlate!35] (0,50) -- (118,50);
    \draw[ctSlate,line width=.55pt] (0,4) -- (229,4);
  \end{tikzpicture}
  \caption{\textbf{Where does ViT-L gain over YOLO26l?}
    Bars show ViT-L minus YOLO26l in mAP points after supervised fine-tuning.
    On TruckDrive the full-range gain masks a reversal beyond 150\,m.
    Each row compares two complete model configurations on the same validation frames (Supplement Table~S5).}
  \label{fig:transfer}
\end{figure}

\paragraph{Argoverse~2 Sensor.}
Across 26 classes and seven cameras, our models reach 15.8 mAP with YOLO26m, 21.3 with YOLO26l and 27.6 with ViT-L within 150\,m~\cite{wilson2021argoverse2}.
The ViT-L configuration scores 19.7 CDS at $560\times896$.
Far3D~\cite{jiang2024far3d} reports 24.4 mAP and 18.1 CDS with VoV-99 at $640\times960$, and 31.6 and 23.9 with ViT-L at $1536\times1536$.
Our evaluation uses a 2\,Hz sample with the ground-height region-of-interest mask.
Far3D describes 10\,Hz annotations, so evaluation frames may differ.

\paragraph{TruckDrive.}
We evaluate all 18,229 frames from 141 validation scenes with five cameras and seven highway classes~\cite{ghilotti2026truckdrive}.
Over 0--250\,m, mAP rises from 17.39 with YOLO26m to 29.96 with YOLO26l and 33.29 with ViT-L.
The range breakdown shows where ViT-L gains over YOLO26l.
It leads by 6.63 points up to 50\,m and 2.55 points from 50 to 150\,m.
Beyond 150\,m the order reverses.
YOLO26l reaches 3.32 mAP and ViT-L reaches 2.26, leaving substantial room for improvement at the longest distances.

\section{Conclusion}
\label{sec:conclusion}

The car in \cref{fig:selection} illustrates why a detector can benefit from better decisions even when it already has an accurate box.
\methodname uses overlapping views to refine depth, compares competing queries before selection and carries track identities across gaps in visibility.
Two experiments show where these choices matter.
On fixed candidates the match score improves mAP at both checkpoints, with the largest gains for pedestrians.
Across four detector configurations, changing which queries persist improves detection without retraining.
The tracking results also show why fewer identity switches alone can be a misleading measure of progress.

The next step is to trace individual candidates from admission through suppression.
Recording which pairs enter the top 300, which change order and which survive NMS would reveal how often the system corrects the ordering in \cref{fig:selection} and how often it introduces a new error.
On TruckDrive, the change in model ordering beyond 150\,m makes distant objects a particularly informative subset for this analysis.

{\small
\bibliographystyle{ieeenat_fullname}
\bibliography{main}
}

\clearpage
\maketitlesupplementary
\appendix
\setcounter{section}{0}
\setcounter{figure}{0}
\setcounter{table}{0}
\setcounter{equation}{0}
\renewcommand{\thefigure}{S\arabic{figure}}
\renewcommand{\thetable}{S\arabic{table}}
\renewcommand{\theequation}{S\arabic{equation}}
\renewcommand{\theHsection}{S\Alph{section}}
\renewcommand{\theHfigure}{S\arabic{figure}}
\renewcommand{\theHtable}{S\arabic{table}}
\renewcommand{\theHequation}{S\arabic{equation}}
\section{Query geometry}
\label{sec:suppl_geometry}

\paragraph{Heading and box alignment.}
A 3D bounding box rotated by $180^\circ$ occupies the same horizontal footprint, while its physical front points in the opposite direction.
We separate these two properties in our 11-dimensional query state, written as
\begin{equation}
  \mathbf b =
  (\mathbf p^\top,\log w,\log l,\log h,s_2,c_2,\ell,\mathbf v^\top)^\top \in \mathbb{R}^{11}.
\end{equation}
Here $(s_2,c_2)=(\sin 2\theta,\cos 2\theta)$ represents the undirected horizontal axis and $\ell$ is the front/rear polarity logit.
For $(s_2,c_2)\ne(0,0)$, let
\begin{equation}
  \begin{aligned}
    \theta_a&=\tfrac12\operatorname{atan2}(s_2,c_2)\in(-\pi/2,\pi/2],\\
    \mathbf e&=(\cos\theta_a,\sin\theta_a)^\top.
  \end{aligned}
\end{equation}
The decoded unit heading is $\mathbf h = \mathbf e$ if $\ell \ge 0$ and $-\mathbf e$ if $\ell < 0$.

\begin{figure}[b]
  \centering
  \begingroup
  \begin{tikzpicture}[x=1cm,y=1cm,line join=round,line cap=round,
    font=\sffamily\footnotesize]
    \foreach \x/\hangle/\eangle/\name/\tone/\sublab in {
      0/70/70/Input/archInk/$70^\circ$ ($\ell>0$),
      2.80/-70/-70/Fixed sign/ctCoral/$-70^\circ$ (flipped),
      5.60/110/-70/Updated sign/ctTeal/$110^\circ$ ($\ell'<0$)} {
      \begin{scope}[shift={(\x,0)}]
        \fill[archIce!85] (0,-.94) arc (-90:90:.94) -- cycle;
        \draw[ctSlate!35,line width=.4pt] (-.98,0) -- (.98,0);
        \draw[archSteel!70,line width=.6pt] (0,-.98) -- (0,.98);
        \draw[ctSlate!55,line width=.45pt] (0,0) circle (.94);

        \begin{scope}[rotate=\hangle]
          \filldraw[fill=\tone!10,draw=\tone!55,line width=.55pt,rounded corners=.8pt]
            (-.42,-.21) rectangle (.42,.21);
        \end{scope}

        \draw[archSteel,densely dashed,line width=.75pt] (\eangle:-.90) -- (\eangle:.90);
        \filldraw[fill=archSteel,draw=white,line width=.4pt] (\eangle:.94) circle (1.5pt);

        \draw[\tone,line width=1.25pt,-{Stealth[length=4.8pt]}] (0,0) -- (\hangle:.84);

        \node[font=\sffamily\bfseries\footnotesize,text=archInk] at (0,1.28) {\name};
        \node[font=\sffamily\scriptsize,text=\tone] at (0,-1.26) {\sublab};
      \end{scope}
    }
    \node[font=\sffamily\scriptsize,text=archSteel!90!archInk] at (2.80,-1.64)
      {Blue dots mark $\mathbf e$ (input) and $\mathbf e'$ (both outputs) in $(-90^\circ,90^\circ]$};
  \end{tikzpicture}
  \endgroup
  \caption{\textbf{Rotating a heading by $+40^\circ$ across $+90^\circ$.}
    The shaded half-plane defines the canonical axis direction.
    After rotation, both boxes share the same footprint and canonical angle of $-70^\circ$.
    Keeping the input polarity reverses the heading by $180^\circ$.
    Since $(\mathbf h')^\top\mathbf e'=-1$, the polarity update gives $\ell'<0$ and recovers the correct heading of $110^\circ$.}
  \label{fig:heading}
\end{figure}
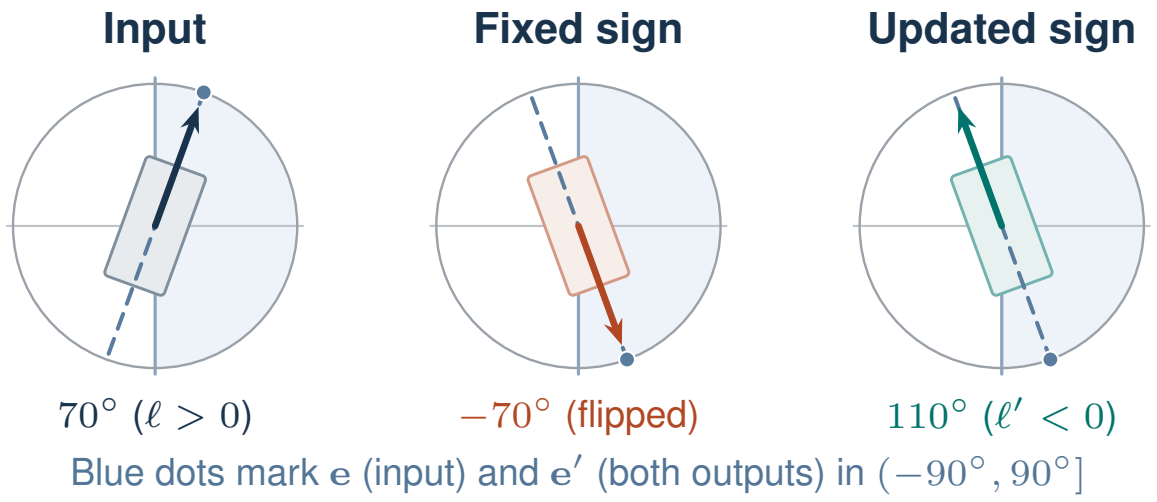

\paragraph{Planar yaw continuity across $\pm\pi/2$.}
Suppose a planar ego yaw rotation changes an object's heading from $70^\circ$ to $110^\circ$ (\cref{fig:heading}).
The canonical half-plane angle wraps from $+70^\circ$ to $-70^\circ$. Holding $\operatorname{sign}(\ell)$ positive would invert the decoded heading by $180^\circ$.
Let $B$ denote the upper-left $2\times2$ block of the relative rotation.
We normalize $B\mathbf h$ to obtain $\mathbf h'=B\mathbf h/\max(\|B\mathbf h\|,10^{-6})=(c',s')^\top$ and compute
\begin{equation}
  s'_2=2s'c',\qquad c'_2=(c')^2-(s')^2,
\end{equation}
decode the new canonical basis $\mathbf e'$, and update polarity via
\begin{equation}
  \ell'=\operatorname{sgn}_{+}\big((\mathbf h')^\top\mathbf e'\big)
       \operatorname{clip}(|\ell|,0.05,10).
\end{equation}
Here $\operatorname{sgn}_{+}$ returns $+1$ at zero.
For planar motion $B=R\in\so{2}$, so $\mathbf h'=R\mathbf h$ has unit norm.
The canonical axis $\mathbf e'$ equals either $\mathbf h'$ or $-\mathbf h'$.
Their dot product selects the sign that recovers $R\mathbf h$, even when the input logit is zero under our decoding convention.
Clipping changes the magnitude of the propagated logit, while preserving the decoded direction.
With pitch or roll the horizontal block need not be a planar rotation, so the same proof does not apply.

\paragraph{Sampling the image pyramid.}
The YOLO26l neck applies separate $1\times1$ convolutions to the stride-4 and stride-8 features to produce 128 channels each.
We bilinearly upsample the latter, sum the branches, apply a $3\times3$ depthwise convolution and project to 256 channels.
For normalized pixel coordinates $\mathbf u\in(0,1)^2$, bilinear sampling uses grid coordinates $2\mathbf u-1$, zero padding and \texttt{align\_corners=False}.
We mask projections outside the image or at camera depth $\leq0.15$\,m.
With $\operatorname{sg}$ denoting stop-gradient, the velocity used to project current keypoints is
\begin{equation}
  \tilde{\mathbf v}=\operatorname{sg}(\mathbf v)+
  \tfrac12\big(\mathbf v-\operatorname{sg}(\mathbf v)\big).
\end{equation}

\paragraph{Temporal buffers.}
The compact YOLO26 and $448\times1344$ ViT-L configurations allocate 24 slots for historical feature maps.
The $512\times1408$ YOLO26l and $640\times1600$ ViT-L configurations allocate 14 and 16 slots, respectively.
Time targets are resolved against stored timestamps.
For example, 24 consecutive past frames span at most 2\,s of history at 12\,Hz.
At the 2\,Hz keyframe rate, all four buffers can accommodate a 4\,s target after warmup.
This is a longer history than the approximately 0.5\,s specified in the \nusc detection submission rules~\cite{nuscenesprotocol}.

\section{Depth and visibility}
\label{sec:suppl_depth}

\begin{table*}[t]
  \centering
  \caption{\textbf{Selected YOLO26l development checkpoints on \nusc validation.}
    These single-pass results vary multiple factors, including initialization, training duration and input size.
    Each epoch count describes the listed training stages, excluding earlier warm starts.
    The first three rows predate the match head.
    SWA denotes stochastic weight averaging~\cite{izmailov2018swa}.
    No row uses box fusion, a post-hoc calibrator or TTA.}
  \label{tab:progression}
  \footnotesize
  \setlength{\tabcolsep}{4pt}
  \begin{tabular*}{\textwidth}{@{\extracolsep{\fill}}lrrrrrrr@{}}
    \toprule
    Training and architecture configuration & Ep. & GMACs & mAP & NDS & mATE & mAOE & mAVE \\
    \midrule
    YOLO26l ($256\times704$) + sparse Gaussian visibility + world model & 36 & 158.3 & 46.87 & 58.25 & 0.524 & 0.355 & 0.202 \\
    ViT-L teacher distillation ($256\times768$) & 36 & 170.5 & 47.08 & 58.40 & 0.511 & 0.352 & 0.200 \\
    Surface--thickness \& duplicate-margin tuning ($256\times768$) & 16 & 170.5 & 47.43 & 58.77 & 0.507 & 0.351 & \textbf{0.196} \\
    7-tap cross-view ray depth \& pre-cutoff ranking ($288\times768$) & 12 & 189.1 & 49.86 & 60.03 & 0.508 & 0.335 & 0.207 \\
    Weight blend, standard memory ($288\times768$) & blend & 189.1 & 50.31 & 60.32 & 0.496 & 0.335 & 0.211 \\
    Track priority and coasting ($288\times768$) & blend & 189.1 & \textbf{51.02} & \textbf{60.89} & \textbf{0.490} & 0.316 & 0.220 \\
    Track priority and coasting ($256\times704$, SWA) & 36+6 & 158.3 & 50.48 & 60.47 & 0.511 & \textbf{0.307} & 0.220 \\
    \bottomrule
  \end{tabular*}
\end{table*}

\paragraph{Proposal depths.}
The compact model favors local maxima by multiplying nonpeak class scores by 0.08 on $P_3$ and 0.06 on the $P_2$ band spanning 25--87.5\% of image height.
For each selected location, a learned offset of at most half a cell adjusts the sampled pixel.
We take the expectation of a categorical depth distribution, scale by camera focal length and add a nonnegative thickness predicted via softplus to obtain $d_0$.
On $P_3$ the second hypothesis is $d_0+1.8+3\operatorname{softplus}(u)$ meters for a learned scalar $u$.
The seeder clips both depths to its configured interval and uses a learned gate for the secondary hypothesis.

\paragraph{Radial regression.}
For a visible finite reference ray $\mathbf r$ of horizontal length $R>0.5$\,m, let $\tilde{\mathbf r}=\mathbf r/R$.
The training target for an assigned query is
\begin{equation}
  d^*=\operatorname{clip}
  \big((\mathbf p^{\mathrm{gt}}_{xy}-\mathbf p_{xy})^\top
  \tilde{\mathbf r}_{xy},-4,4\big).
\end{equation}
We distribute unit mass linearly between the two adjacent half-meter bins and minimize cross-entropy.
The radial head applies a 64-unit hidden layer to the query and nine detached inputs (seven similarities, overlap flag and scaled range).
Single-view queries retain the range input and receive zero similarities.
If no view is valid or $R\le0.5$\,m, we mask the loss and apply zero displacement.
We stop gradients through the sampled descriptors and ray direction.

For a valid ray, logits $z_j$ produce softmax probabilities $\pi_j$ over displacements $b_j=j/2$\,m.
Before spatial clipping, symmetric pairing gives
\begin{equation}
\begin{aligned}
  \Delta r&=\sum_{j=1}^8(\pi_j-\pi_{-j})\,b_j,\\
  \frac{\partial\Delta r}{\partial z_j}&=\pi_j(b_j-\Delta r).
\end{aligned}
\end{equation}
Thus equal logits give zero offset but derivative $b_j/17$ for each bin.
The horizontal displacement has magnitude $|\Delta r|$, while the vertical displacement is $\Delta r\,r_z/R$.
Clipping to the spatial domain can shorten the update.

\paragraph{Gaussian visibility.}
We place three oriented Gaussians around each of 256 high-confidence queries and unproject the 64 most salient $P_3$ pixels per camera for additional context.
The resulting six-camera set contains 1,152 Gaussians.
The context elements are initialized from image locations, in contrast to the scene-level queries of GaussianFormer~\cite{huang2024gaussianformer}.
For a projected Gaussian of center $\mathbf u_g$, scale $a_g$ and opacity $\alpha_g$, define
\begin{equation}
\begin{aligned}
  D_{ig}&=\|\mathbf u_i-\mathbf u_g\|^2/(2a_g^2+10^{-4}),\\
  w_{ig}&=\mathbb I[D_{ig}<12]\min(0.995,\alpha_g e^{-D_{ig}}).
\end{aligned}
\end{equation}
For visibility at query $i$, we remove its own Gaussians and set invalid projections to zero.
Ordering the remainder by increasing camera depth ($h\prec g$), we compute
\begin{equation}
\begin{aligned}
  W_{ig}&=w_{ig}\prod_{h\prec g}(1-w_{ih}),\qquad
  O_i=\sum_g W_{ig},\\
  \hat d_i&=\frac{\sum_g W_{ig}d_g}{\max(O_i,10^{-4})}.
\end{aligned}
\end{equation}
The ranking branch uses front transmittance and the residual $O_i\,\operatorname{clip}((d_i-\hat d_i)/\max(d_i,1.5),-2,2)$, among other features.
The compact model detaches its input states, logits, query and image features and disables box corrections.
During training the projected $P_3$ depth map supervises hit opacity, depth error, empty space in front of the observed surface and concentration of weights along a ray.
This map is generated before extra LiDAR sweeps are added to the separate pillar teacher.

\paragraph{Gaussian ranking.}
Both scoring settings retain the learned ranker $G$.
Its attention uses pairwise distances, range and height differences, ray alignment, score differences and class agreement.
Within the 256 proposals a separate Hungarian assignment minimizes $d-1.5p_{ic}$ for horizontal distance $d$ in meters and ground-truth class $c$.
We retain matches with $d<3.5$.
Weighted binary cross-entropy trains $G_i$ toward $\max(0.05,e^{-d/1.5})$ on those matches and zero otherwise.
For ranking, the score is
\begin{equation}
   u_i=(\max_c p_{ic})Q_i^{0.55}\max(G_i,10^{-4})^{0.45}.
\end{equation}
Each retained match $i$ competes against up to 64 highest-scoring negatives $j$ via $\operatorname{softplus}(8(0.08-u_i+u_j))$.
The compact model weights cross-entropy by 1.80 and the pairwise loss by 1.40.

\begin{table*}[t]
  \centering
  \caption{\textbf{Class AP on \nusc validation at two checkpoints of the same run.}
    For each checkpoint we score the same 576 cached queries with the learned match factor off and on.
    The factor can change the selection of 300 pairs and their subsequent ordering.
    Class differences use the displayed AP values.
    We compute mAP from the unrounded evaluation results.
    Const., Ped., Moto.\ and Cone denote construction vehicle, pedestrian, motorcycle and traffic cone.}
  \label{tab:perclass}
  \footnotesize
  \setlength{\tabcolsep}{2pt}
  \begin{tabular*}{\textwidth}{@{\extracolsep{\fill}}lrrrrrrrrrrr@{}}
    \toprule
    Match factor & Car & Truck & Bus & Trailer & Const. & Ped. & Moto. & Bicycle & Cone & Barrier & mAP \\
    \midrule
    6 epochs, off & 65.82 & 43.57 & 46.89 & 18.47 & 15.98 & 53.34 & 50.41 & 48.41 & 71.49 & 58.60 & 47.30 \\
    6 epochs, on & 66.63 & 43.89 & 47.60 & 18.29 & 16.23 & 57.68 & 52.18 & 49.18 & 72.74 & 59.69 & 48.41 \\
    $\Delta$AP & $+0.81$ & $+0.32$ & $+0.71$ & $-0.18$ & $+0.25$ & $\mathbf{+4.34}$ & $+1.77$ & $+0.77$ & $+1.25$ & $+1.09$ & $\mathbf{+1.11}$ \\
    \midrule
    12 epochs, off & 68.04 & 45.39 & 50.45 & 19.38 & 16.57 & 54.40 & 50.85 & 48.47 & 72.39 & 61.61 & 48.76 \\
    12 epochs, on & 68.77 & 45.82 & 51.14 & 19.60 & 16.79 & 58.26 & 52.45 & 49.46 & 73.53 & 62.76 & 49.86 \\
    $\Delta$AP & $+0.73$ & $+0.43$ & $+0.69$ & $+0.22$ & $+0.22$ & $\mathbf{+3.86}$ & $+1.60$ & $+0.99$ & $+1.14$ & $+1.15$ & $\mathbf{+1.10}$ \\
    \bottomrule
  \end{tabular*}
\end{table*}

\section{Ranking and training details}
\label{sec:suppl_training}

\paragraph{The 22 input features.}
Let $s_i=\max_c p_{ic}Q_i^{0.55}$ and let $c_i$ be its maximizing class.
With horizontal position $\mathbf x_i$ in the reference frame, write $r_i=\max(\|\mathbf x_i\|,0.5)$, $\mathbf a_i=\mathbf x_i/r_i$, and let $[x]_l^u$ denote clipping to $[l,u]$.
We detach every descriptor entry.
The following groups specify their order.

\begin{list}{}{\setlength{\leftmargin}{3.35em}\setlength{\labelwidth}{2.85em}\setlength{\labelsep}{0.5em}}
  \item[(1--4)] Peak score $s_i$, mean quality $Q_i$, the top-two class logit gap clipped to $[0,10]$ and divided by 5, and summed binary class entropy divided by 3.
  \item[(5--9)] Range $[r_i/60]_0^5$, height $[z_i/5]_{-1.5}^{1.5}$, and the three log dimensions, each clipped to $[-2.5,3.5]$ and divided by 3.
  \item[(10--13)] The dot and signed cross products of $\mathbf a_i$ with the decoded heading, speed $[\|\mathbf v_i\|/15]_0^2$ and radial velocity $[\mathbf v_i^\top\mathbf a_i/15]_{-2}^2$.
  \item[(14--18)] For neighbors $j\ne i$ with $c_j=c_i$, use distance $d_{ij}=(\|\mathbf x_i-\mathbf x_j\|^2+10^{-4})^{1/2}$.
  Define $d_n$ as the minimum for $s_j\ge0.05$ and $d_h$ as the minimum for $s_j>s_i$, capping both at 30\,m and using 30 for an empty set.
  The features are $d_n/10,e^{-d_n},d_h/10,e^{-d_h},e^{-d_h/2.5}$.
  \item[(19--22)] Use same-class score maxima $m_1,m_3$ over other queries at distances below 1 and 3\,m, the directional score $\rho_i$ below, and $s_i-m_1$.
  Empty maxima give zero.
\end{list}
The directional score considers all classes and is
\begin{equation}
 \rho_i=\max_{\substack{j:\ s_j>s_i,\ r_i-r_j>0.25\,\mathrm{m}\\
                   \mathbf a_i^\top\mathbf a_j>0.96}}
       (\mathbf a_i^\top\mathbf a_j)s_j .
\end{equation}
This cue uses a ray from the coordinate origin, whereas the depth correction uses a particular camera's optical center.

\paragraph{Match head.}
We concatenate the descriptor with the 256-dimensional query.
The hidden layer uses layer normalization and SiLU.
The output has $4C$ logits.
For cross-entropy, positives receive class weights and negatives receive $\max(s^0_{ic},0.015)$.
We normalize the two weighted means separately and average the nonempty terms.
The pairwise loss weights each valid positive--negative pair by its class weight.
The compact model uses weights 0.95, 1.35, 2.35, 1.85, 2.50, 1.00, 1.45, 1.65, 1.05 and 1.00 for car, truck, construction vehicle, bus, trailer, barrier, motorcycle, bicycle, pedestrian and traffic cone, respectively.
The targets and the base scores in the pair loss are detached.
The 1.20-weighted cross-entropy and 0.90-weighted pair loss both train the query representation through the match head.

\paragraph{Fine-tuning for the cached comparison.}
The $288\times768$ model starts from the 47.43 mAP $256\times768$ checkpoint in \cref{tab:progression}.
We train for 12 additional epochs using AdamW with weight decay 0.01 and gradient norm clipping at 25.
Each forward batch contains 16 samples across eight devices, with four-step accumulation for an effective batch size of 64.
The base learning rate is $6\times10^{-5}$, with 350 warmup iterations starting at one tenth of the base rate and cosine decay to one percent.
The radial and match heads use a 2.5 multiplier on that rate.
We evaluate the same run at iterations 10,554 and 21,108 (\cref{tab:perclass}).
We reset memory between scenes and cache box states, classification and quality logits, match probabilities, geometric features and hidden ranking features in half precision.
The visibility branch's output states and ranking logits use single precision.
Both scoring settings read this same mixed-precision cache.
These epochs count only the fine-tuning phase.

\paragraph{Student assignment and localization quality.}
The compact student uses a separate Hungarian assignment per joint layer.
Its cost adds twice the positive-minus-negative focal classification cost to one quarter of a weighted sum of distances.
The distances are 3D center $L_1$, horizontal center $L_2$, log-dimension $L_1$, double-angle axis $L_1$ and velocity $L_1$, with weights 3.6, 1.4, 0.8, 0.6 and 0.35.
In the compact configuration a previously assigned slot within 8\,m of its prior object receives a cost reduction of 10 and competing slots receive a penalty of 4 for that object.
A slot whose prior object disappears or fails the gate receives a cost penalty of 2.
These terms require instance labels and apply only during training.
The assigned student can differ from both the nearest query and the greedy match.

For assigned query $a$ with horizontal error $d$ and yaw error $\Delta\theta$, the quality target at radius $r$ is
\begin{equation}
 y_{ar}=e^{-(d/r)^2/2}
 \big(0.75+0.25\max(0,\cos\Delta\theta)\big).
\end{equation}
The angular factor is one for barriers and traffic cones.
For unmatched queries we supervise the top 32 by peak class probability, keeping only those above 0.12.
Their target is zero, with binary cross-entropy weight $0.25\,\operatorname{sg}(Q_i)^2$.
In frames with no ground truth all queries receive zero targets with weight 0.25.

\paragraph{Two duplicate penalties.}
Let $\mathcal D(x)$ contain the unmatched queries less than 2.5\,m horizontally from center $x$.
Let $z_{ic}$ be the class logit and $\bar z_i$ the mean of four quality logits.
At every joint layer the detector compares $a$ with the strongest competitor around its \emph{predicted} center $x_a$ for the assigned class $c$.
For $H_{ic}=z_{ic}+0.55\bar z_i$ the penalty is
\begin{equation}
  0.35\operatorname{softplus}\!\left(1-H_{ac}
       +\max_{b\in\mathcal D(x_a)} H_{bc}\right).
\end{equation}

The second penalty uses cached ViT-L predictions.
The teacher score is $s_t=\max_c p_{tc}Q_t^{0.55}$.
We retain candidates with $s_t\ge0.04$ or $\max_c p_{tc}\ge0.05$.
Teacher assignment minimizes horizontal distance minus $0.25s_t$ subject to same-class matching and a 2.2\,m gate.
For a match of class $c$, we set $w_t=[s_t]_{0.15}^{0.98}$ and raise the teacher target for this class to $\max(p_{tc},w_t)$.
Other probabilities are preserved under quality-focal weighting~\cite{li2020gfl}.

In layers 3--5 we compare the assigned student with competitors around the teacher-confirmed \emph{ground-truth} center $x_g$.
The score $L_{ic}=\log\sigma(z_{ic})+0.55\log\sigma(\bar z_i)$ takes the sigmoid of the mean quality logit, while $Q_i$ averages sigmoid values.
The penalty is
\begin{equation}
  \operatorname{softplus}\!\left(0.65w_t-L_{ac}
                           +\max_{b\in\mathcal D(x_g)}L_{bc}\right).
  \label{eq:dup_margin}
\end{equation}
Each penalty skips empty neighborhoods.
An additional penalty at layers 4--5 suppresses high-confidence unmatched queries over 3\,m from both ground truth and valid teacher boxes.
The compact student also receives dense ViT-L features during training.
The ViT-L detector itself omits this teacher.

\paragraph{Depth and LiDAR supervision.}
The surface head on $P_2$--$P_4$ uses a log-depth regression loss, a soft categorical depth loss and a free-space penalty $-\log(1-\sum_{b:\,d_b<d_s-0.6}p_b)$.
Here $d_s$ is the observed surface depth and $p_b$ the probability of depth bin $d_b$ in meters.
The foreground thickness target is $[d_c-d_s]_0^8$ for center depth $d_c$.
In the compact comparison the pillar teacher adds nine ego-compensated sweeps to the reference sweep.
It uses a $160\times160$ BEV grid to supervise $P_3/P_4$ image features, queries in layers 3--5 and one-step dynamics.
Auxiliary perspective heads predict centers and boxes.
The compact and ViT-L configurations enable $P_2$ center supervision in addition to $P_3/P_4$, while the $512\times1408$ YOLO26l configuration omits the $P_2$ center head.

\paragraph{Future supervision during training.}
Following latent world modeling~\cite{li2025law}, a training branch lifts $P_3$ and $P_4$ into a $48\times48\times128$ BEV representation over $[-48,48]^2$\,m.
It learns ego-warped FiLM transitions~\cite{perez2018film} against a moving-average encoder with variance regularization~\cite{bardes2022vicreg}.
Occupancy targets are 0.5 and 1\,s ahead.
Query trajectories also include a 1.5\,s target.
We remove this branch and the teacher and auxiliary heads at inference.

\begin{table*}[t]
  \centering
  \caption{\textbf{Calibration and the number of candidates passed to NMS.}
    The same two \nusc validation caches as in \cref{tab:perclass} retain the neural match factor throughout.
    Pool is the number of query--class pairs scored by the calibrator.
    Cap is the number retained after calibration and before circular NMS.
    Each checkpoint has separate calibrators for the 300- and 900-pair pools.
    The last two rows reuse identical calibrated scores within each checkpoint.
    No row uses weighted box fusion or test-time augmentation.}
  \label{tab:calibration}
  \footnotesize
  \setlength{\tabcolsep}{3pt}
  \begin{tabular*}{\textwidth}{@{\extracolsep{\fill}}rrrrrrrrrr@{}}
    \toprule
    & & \multicolumn{4}{c}{6 epochs} & \multicolumn{4}{c}{12 epochs} \\
    \cmidrule(lr){3-6}\cmidrule(lr){7-10}
    Pool & Cap & mAP & NDS & mATE & mAVE & mAP & NDS & mATE & mAVE \\
    \midrule
    300 & 300 & 49.826 & 59.464 & 0.526 & 0.231 & 50.987 & 60.573 & 0.507 & 0.222 \\
    900 & 300 & 49.859 & 59.497 & 0.525 & 0.229 & 50.980 & 60.591 & 0.506 & 0.220 \\
    900 & 500 & 49.947 & 59.435 & 0.530 & 0.232 & 51.091 & 60.526 & 0.512 & 0.223 \\
    \bottomrule
  \end{tabular*}
\end{table*}

\section{Evaluation protocols}
\label{sec:suppl_additional}

\begin{table*}[t]
  \centering
  \caption{\textbf{Online camera-based tracking on \nusc validation.}
    Checked IDs validate track continuity and assign new IDs when needed.
    Detector IDs retain one box per valid ID, with possible internal reassignment.
    The YOLO26l intervention also lowers the reporting threshold from 0.12 to 0.09 and enables priority, seed masking and coasting.
    The last two intermediate ViT-L rows hold class thresholds and BEV NMS fixed. ReID changes both which matches are allowed and their costs.
    $^*$ marks the $512\times1408$ temporal fine-tune, and $^\dagger$ a separate three-run ViT-L weight average (59.09 mAP, 65.76 NDS).
    GMACs for published trackers are analytical estimates.
    Dashes indicate unavailable values.
    Bold marks the best value per metric within each block.}
  \label{tab:nuscenes_track}
  \footnotesize
  \setlength{\tabcolsep}{3pt}
  \begin{tabular*}{\textwidth}{@{\extracolsep{\fill}}llrrrrr@{}}
    \toprule
    Method / Association & Mode & GMACs & AMOTA & AMOTP & MOTA & IDS \\
    \midrule
    Sparse4Dv3 (R50)~\cite{lin2023sparse4dv3} & Online & $\sim\!180$ & 49.00 & 1.164 & 43.60 & 430 \\
    PF-Track (V2-99)~\cite{pang2023pftrack} & Online & $\sim\!2150$ & 47.90 & 1.227 & 43.50 & \textbf{181} \\
    ADA-Track++ (V2-99)~\cite{ding2024adatrackplus} & Online & $\sim\!2210$ & 50.40 & 1.197 & 44.50 & 613 \\
    Sparse4Dv3 (R101)~\cite{lin2023sparse4dv3} & Online & $\sim\!950$ & \textbf{56.70} & \textbf{1.027} & \textbf{51.50} & 557 \\
    \midrule
    \multicolumn{7}{@{}l}{\emph{Shared weights, YOLO26l ($288\times768$, $189.1$\,G)}} \\
    Standard memory bank & Checked IDs & -- & 43.08 & 1.181 & 37.12 & 3356 \\
    Online post-association & Online & -- & 49.23 & 1.063 & 41.93 & 927 \\
    Modified memory and matching & Detector IDs & -- & \textbf{50.49} & \textbf{1.053} & \textbf{44.86} & \textbf{653} \\
    \midrule
    \multicolumn{7}{@{}l}{\emph{Shared weights, intermediate ViT-L ($448\times1344$, pre-SWA)}} \\
    Uncoasted persistent IDs & Checked IDs & -- & 53.28 & 1.048 & 48.55 & 2985 \\
    Online post-association & Online & -- & 58.40 & 0.943 & \textbf{52.17} & 846 \\
    Online with class thresholds & Online & -- & \textbf{58.64} & 0.924 & 50.90 & 848 \\
    + 64-D contrastive ReID & Online & -- & 58.14 & \textbf{0.911} & 50.42 & \textbf{813} \\
    \midrule
    \multicolumn{7}{@{}l}{\emph{\methodname with distance-adaptive memory and detector IDs}} \\
    YOLO26l ($256\times704$) & Detector IDs & -- & 50.55 & 1.056 & 45.39 & \textbf{550} \\
    YOLO26l ($288\times768$) & Detector IDs & -- & 50.54 & 1.057 & 45.44 & 602 \\
    YOLO26l ($512\times1408$)$^*$ & Detector IDs & -- & 53.97 & 0.999 & 47.27 & 684 \\
    ViT-L ($448\times1344$)$^\dagger$ & Detector IDs & -- & \textbf{60.14} & \textbf{0.941} & \textbf{52.46} & 939 \\
    \bottomrule
  \end{tabular*}
\end{table*}

\begin{table*}[t]
  \centering
  \caption{\textbf{Supervised transfer to Argoverse~2 and TruckDrive.}
    We fine-tune from \nusc and evaluate a single stream without fusion, score calibration or test-time augmentation.
    In Panel A we sample Argoverse~2 Sensor validation frames at 2\,Hz using the ground-height ROI mask~\cite{wilson2021argoverse2}.
    The reference results from Far3D Table~1~\cite{jiang2024far3d} may use different frames.
    Panel B covers all 141 TruckDrive validation scenes.
    The Far3D result in TruckDrive Table~4~\cite{ghilotti2026truckdrive} may use a different split.
    SR, MR and LR denote range-specific mAP.
    Bold marks the best reported metric in Panel A and the best of our three validation runs in Panel B.}
  \label{tab:longrange}
  \footnotesize
  \setlength{\tabcolsep}{2.5pt}
  \begin{tabular*}{\textwidth}{@{\extracolsep{\fill}}llllrrrrrr@{}}
    \toprule
    \multicolumn{10}{@{}l}{\emph{A. Argoverse~2 Sensor \texttt{val} ($0\text{--}150$\,m, $7$ cameras, $26$ classes)}} \\
    Method & Backbone & Split / Init & Size & Ep. & mAP & CDS & mATE & mASE & mAOE \\
    \midrule
    PETR~\cite{liu2022petr} & VoV-99 & \texttt{val} & $640\times960$ & -- & 17.6 & 12.2 & 0.911 & 0.339 & 0.819 \\
    Sparse4Dv2~\cite{lin2023sparse4dv2} & VoV-99 & \texttt{val} & $640\times960$ & -- & 18.9 & 13.4 & 0.832 & 0.343 & 0.723 \\
    StreamPETR~\cite{wang2023streampetr} & VoV-99 & \texttt{val} & $640\times960$ & -- & 20.3 & 14.6 & 0.843 & 0.321 & 0.650 \\
    Far3D~\cite{jiang2024far3d} & VoV-99 & \texttt{val} & $640\times960$ & -- & 24.4 & 18.1 & 0.796 & 0.304 & 0.538 \\
    Far3D~\cite{jiang2024far3d} & ViT-L & \texttt{val} & $1536\times1536$ & -- & \textbf{31.6} & \textbf{23.9} & \textbf{0.732} & \textbf{0.303} & \textbf{0.459} \\
    \textbf{\methodname} & YOLO26m & \texttt{val} (\nusc init) & $448\times896$ & 12 & 15.8 & 10.9 & 0.798 & 0.382 & 0.754 \\
    \textbf{\methodname (SWA)} & YOLO26l & \texttt{val} (\nusc init) & $512\times896$ & 12 & 21.3 & 15.1 & 0.735 & 0.356 & 0.698 \\
    \textbf{\methodname} & ViT-L & \texttt{val} (\nusc init) & $560\times896$ & 12 & 27.6 & 19.7 & 0.734 & 0.345 & 0.666 \\
    \midrule
    \multicolumn{10}{@{}l}{\emph{B. TruckDrive long-range highway detection ($0\text{--}250$\,m, $5$ cameras, $7$ classes)}} \\
    Method & Backbone & Split / Init & Size & Ep. & Full mAP & SR ($0\text{--}50$\,m) & MR ($50\text{--}150$\,m) & LR ($150\text{--}250$\,m) & NDS \\
    \midrule
    Far3D~\cite{jiang2024far3d,ghilotti2026truckdrive} & -- & paper~\cite{ghilotti2026truckdrive} & -- & -- & 14.04 & 35.54 & 11.07 & 0.33 & -- \\
    \cmidrule(lr){1-10}
    \textbf{\methodname (SWA)} & YOLO26m & \texttt{val} (\nusc init) & $448\times896$ & 6 & 17.39 & 44.91 & 10.97 & 1.24 & 29.32 \\
    \textbf{\methodname} & YOLO26l & \texttt{val} (\nusc init) & $512\times896$ & 6 & 29.96 & 60.22 & 23.60 & \textbf{3.32} & 35.34 \\
    \textbf{\methodname} & ViT-L & \texttt{val} (\nusc init) & $504\times896$ & 6 & \textbf{33.29} & \textbf{66.85} & \textbf{26.15} & 2.26 & \textbf{36.40} \\
    \bottomrule
  \end{tabular*}
\end{table*}

\paragraph{Recalibration at fixed and expanded admission.}
All three settings in \cref{tab:calibration} retain the neural match factor $\bar p_{ic}^{0.45}$.
For each checkpoint we first calibrate the 300 query--class pairs admitted by \texttt{Raw}, before circular suppression.
The calibrator uses gradient-boosted trees and isotonic regression as described below.
Relative to the same candidates with neural scoring alone, calibration adds 1.415 mAP at epoch 6 and 1.129 at epoch 12.
This measures how much can still be gained once admission is fixed.

For the second fit, the \texttt{PP} score admits 900 pairs.
We select settings by fast mAP on 24 training scenes.
Both fits consider calibration strengths $\alpha\in\{0.50,0.75,1.00\}$.
For the larger pool we also evaluate the neural factor off and on and caps of 300, 400 and 500 pairs before NMS.
At both checkpoints the search selects the neural factor on and a cap of 500.

Two comparisons separate the role of the cap from that of the fitted scores.
With both caps set to 300, the wider pool changes mAP by $+0.033$ and $-0.007$ points at epochs 6 and 12.
The admission scores and calibrators differ, so this comparison leaves the effect of moving the neural head across the cutoff unresolved.
Holding the 900-pair scores fixed and raising the cap from 300 to 500 adds 0.089 and 0.111 mAP, while NDS falls by 0.063 and 0.065.
Translation and velocity errors increase at both checkpoints.
We compute differences before rounding the table entries.

\paragraph{Memory and detector-managed IDs.}
The standard bank propagates existing slot IDs and assigns new IDs to unassigned queries whose peak classification score reaches 0.12.
The modified bank also matches unassigned queries, including fresh proposals, to coasting tracks.
It requires the same class, a size-normalized horizontal distance within an age-dependent gate, and sufficient cosine similarity of query features.
For a feasible pair, let $d$ be the size-normalized distance, $g$ the distance gate and $c$ the feature cosine similarity.
Hungarian assignment uses cost $d/\max(g,1)+\lambda(1-c)$ with default $\lambda=1.2$.
A matched query inherits the track's ID.
A stronger fresh proposal can also take over a weakened active track's ID after a duplicate check.
At the output, circular NMS can transfer an unused ID from a suppressed query to an unassigned winner of the same class.
These operations manage identity inside the detector without an external tracker.
The reported ID counts measure the complete policies, including any such transfers.

The confidence used for memory is $\max_c p_{ic}(0.35+0.65Q_i)$.
The detector commits the memory before applying the neural match head.
For a continuing query we take the greater of its current confidence and decayed stored confidence.
Before selecting persistent slots we downweight candidates near stronger competitors.
The spatial factor decreases linearly from one at 0.40\,m to zero at 0.85\,m in 3D.
The comparison factor is the positive score gap divided by 0.03 and clipped to one.
The maximum product over competitors reduces the score by up to 85\%.
With priority enabled, continuing tracks with an observation score of at least 0.10 receive a 0.35 bonus for this comparison only.
Coasting retains temporarily unobserved tracks at decayed confidence as slots permit.
The original configuration uses a 0.65 decay factor and the modified policy allows 0.76.

The 50.49 AMOTA result in \cref{tab:nuscenes_track} also enables a seed mask.
Its default settings suppress new proposals by up to 88\% around tracks scoring at least 0.22, with a linear falloff from 0.45 to 1.05\,m.

\paragraph{Tracking output.}
In \cref{tab:nuscenes_track}, the \emph{Checked IDs} protocol processes detections above threshold in descending score order.
An existing ID continues only if its track is available, the classes agree and the center lies within a jump limit of the predicted position.
Other accepted detections receive new IDs, even if the detector provided none.
This procedure disables lost-track relinking.
The \emph{Detector IDs} protocol requires a nonnegative detector ID and a score at least as high as the threshold. It outputs the highest-scoring box per ID in each frame.

The $288\times768$ reporting threshold is 0.12 for standard memory and 0.09 for both the modified bank and external association.

\paragraph{Matched ReID comparison.}
For intermediate ViT-L, checked IDs use 0.20 and the first online association row uses 0.18.
The next two rows apply BEV NMS and the same thresholds of 0.15 for car and bus, 0.14 for truck, 0.16 for trailer, motorcycle and bicycle, and 0.21 for pedestrian.
Both use the same predictions and emit 137,228 boxes each.
The first disables appearance matching.
The second uses a 64-dimensional embedding to gate relinking by cosine similarity and track age, and adds $0.35$ times the cosine distance to the assignment cost.
Together these changes reduce ID switches by 35 while MOTA falls by 0.48 points and AMOTA by 0.50.

\paragraph{Distance-adaptive memory.}
The $512\times1408$ temporal fine-tune starts from an earlier average and uses the mean of epochs 4, 5 and 6 of the final six-epoch stage.
All distance-adaptive results use a reporting threshold of 0.09.
The $288\times768$ result of 50.54 AMOTA and 602 IDS uses raw scores with the seed mask disabled.
The ViT-L detector-ID result at 60.14 AMOTA uses weights averaged across three runs.

\paragraph{Raw selection.}
On \nusc there are 5,760 or 9,000 query--class pairs per frame.
The \texttt{Raw} detector selects 300 by $A_{ic}=p_{ic}\bar p_{ic}^{0.45}$ and reorders them by $F_{ic}=A_{ic}Q_i^{0.55}G_i^{0.45}$ (main paper, Sec.~3).
It then applies per-class circular NMS.
The cached evaluator uses suppression radii of 1.36, 2.04, 2.04, 2.38, 2.72, 0.5525, 0.7225, 0.7225, 0.4675 and 0.2975\,m for car, truck, construction vehicle, bus, trailer, barrier, motorcycle, bicycle, pedestrian and traffic cone, respectively.
These suppression radii are distinct from the four matching distances.
The cached baseline removes $\bar p_{ic}^{0.45}$ from both scores and leaves all other inputs unchanged.

\paragraph{Post-processing and flip augmentation.}
For \texttt{PP}, each stream retains 900 pairs by $p_{ic}Q_i^{0.30}G_i^{0.45}$ with the match factor $\bar p_{ic}^{0.45}$ when enabled.
It recomputes scores with quality exponent 0.55 before optional recalibration.
For \texttt{PP+TTA}, horizontal image flips are applied consistently across a second causal stream and both sets of candidates are combined in a common 3D frame.

Optional class score floors and circular NMS select anchors.
The fusion radius is configurable, with zero disabling box fusion.
Other in-range candidates are assigned to their nearest same-class anchor subject to distance and relative score gates.
Within a cluster the weight of candidate $j$, at distance $d_j$ from the anchor with score $s_j$ and class NMS radius $R_c$, is proportional to
\begin{equation}
  s_j^\gamma\exp\!\left(
  -\frac{d_j^2}{2\max(0.35R_c,0.15)^2}\right).
\end{equation}
We average centers, metric box dimensions and velocities for moving classes.
For yaw, we average the double-angle sine and cosine, halve the resulting angle and choose its polarity by a weighted heading vote.
A degenerate vote over axes leaves the anchor yaw unchanged.
The two-stream protocol can blend the anchor score with the highest supporting score from the other stream, using zero when unsupported.
The final export retains at most 500 boxes per frame.

\paragraph{Post-hoc calibration.}
Per class we fit a gradient-boosted tree regressor $f$ to the mean of the four binary match outcomes.
Inputs include geometry, motion, nearby proposals, classification and quality logits, and hidden features from the ranking branch.
We also fit isotonic regression $h$ on the uncalibrated score $s$.
Writing $L(p)=\operatorname{logit}([p]_{0.001}^{0.999})$, the adjusted score is
\begin{equation}
  \sigma\big(L(s)+\alpha[L(f(\mathbf x))-L(h(s))]_{-4}^{4}\big).
\end{equation}
For the validation comparisons, the calibrator uses 104 training scenes for fitting, another 24 for selecting settings and 32 for development checks.
These subsets can overlap the detector's training data.
The corresponding standard-memory references are the $288\times768$ weight blend and the $512\times1408$ average of fine-tuning epochs 2, 4 and 6.

\paragraph{Test exports with 700-scene detector fitting.}
The $256\times704$ YOLO26l export uses an equal blend of two checkpoints selected by validation performance.
Its \texttt{PP} and \texttt{PP+TTA} configurations use 900 candidates per stream, no positive score floors and final output caps of 300 and 350.
The observed maximum counts per frame were 276 in \texttt{Raw}, 300 in \texttt{PP} and 350 in \texttt{PP+TTA}.
The $448\times1344$ ViT-L export uses a single run averaged at fine-tuning epochs 4, 5 and 6, with coasting enabled.
Neither uses a tree-based calibrator.
The validation score of 59.00/65.62 for ViT-L was obtained before coasting.
In the $288\times768$ \texttt{Raw} test run we use blended weights with coasting.
The $512\times1408$ \texttt{Raw} test run uses a 35/65 blend of earlier and fine-tuned weights with coasting.
The 512-pixel post-processed runs use the separate average of epochs 2, 4 and 6.

For the $288\times768$ and $512\times1408$ calibrated test runs we use five folds over the 150 validation scenes.
We compare calibrators fitted on 104 training scenes, on validation folds alone, or on a combination with validation samples weighted once or twice.
Both resolutions select $\alpha=0.50$ and double weight for validation samples.
We then refit on all 104 training and 150 validation scenes.
This procedure uses validation labels for calibration and selection, while the neural detector was trained on 700 scenes.

\paragraph{Test export with 850-scene fine-tuning.}
The 62.83 mAP and 68.08 NDS result uses a separate $640\times1600$ ViT-L model.
We choose a weight combination and post-processing settings using validation data and the unlabeled test location distribution.
For each location $\lambda$ we weight validation frames by $P_{\rm test}(\lambda)/P_{\rm val}(\lambda)$ to obtain a reweighted mAP.
The mAP term in the selection objective combines 70\% ordinary and 30\% reweighted validation mAP, alongside a proxy NDS term.
This is test-distribution information, even though no test annotations enter the procedure.

Starting from the selected anchor weights, we fine-tune for three epochs on all 850 scenes (34,149 keyframes).
We average the last two checkpoints and use 72\% of this average and 28\% of the initial anchor.
Only validation predictions are available for fitting this calibrator. Five-fold validation selects the strength $\alpha=0.50$ within that fixed data choice.
The final fit uses all 6,019 cached validation frames from the anchor before fine-tuning.
Inference uses two causal streams, calibration and weighted box fusion.

\paragraph{Supervised transfer.}
\Cref{tab:longrange} reports target-dataset fine-tuning from \nusc weights.
Argoverse~2 Sensor~\cite{wilson2021argoverse2} uses seven ring cameras and 26 classes.
We train for 12 epochs at 2\,Hz and evaluate those sampled validation keyframes within 150\,m using the Argoverse evaluator with the ground-height region-of-interest mask.
The detector's horizontal domain extends to $\pm152.4$\,m on each axis.
The published reference evaluations~\cite{jiang2024far3d} may use different sampling.

TruckDrive~\cite{ghilotti2026truckdrive} uses five cameras and seven classes.
We train for six epochs from 3D box annotations without the surface-depth and world-model auxiliary heads.
The 18,229 validation frames cover 141 scenes.
The evaluator uses a 6\,m center-distance threshold and the region $[-150,250]\times[-100,100]\times[-12,12]$\,m.
Full-range and distance-bin mAP are computed separately.
The published Far3D comparison may use a different split.

\section{Estimating inference compute}
\label{sec:compute_estimates}

\paragraph{Coverage.}
Our YOLO26 figures approximate convolution and matrix-product MACs for six current images and temporal fusion with cached history.
One MAC denotes a multiply--add.
A representative count for the $288\times768$ configuration is 189.1\,GMACs.
An alternative estimate of 194.7\,GMACs includes an allowance for bilinear sampling and pointwise operations.
The allowance depends on the sampling pattern and is not a measured end-to-end cost.
We omit training branches, host-side calibration, NMS and box fusion.
Each additional flip stream repeats the neural pass.
We lack comparable verified ViT-L profiles and latency measurements.

\paragraph{Individual components.}
At $256\times704$ the YOLO26l stride-4 neck applies its coarse projection at quarter area.
For six cameras the convolution count is
\begin{equation}
\begin{aligned}
  M_{P_2}&=6\cdot64\cdot176\cdot128\\
         &\quad{}\times(256+256/4+9+256)\\
         &\simeq5.061\,\mathrm{GMACs}.
\end{aligned}
\end{equation}
The ranking head's linear layers cost $N(278\cdot128+128\cdot40)$ MACs, or 0.0234 and 0.0366\,GMACs at $N=576$ and $900$.
The descriptor also computes pairwise distances and directional similarities with quadratic time and memory in $N$.
We make no latency claim for this head or the memory policy.

\paragraph{Published methods.}
For context we estimate dominant convolution, linear and attention terms from representative architectures with cached history.
A grouped convolution costs $H_o W_o C_o k_h k_w C_i/g$ MACs per image for $g$ groups.
We omit interpolation, indexing, normalization, activations and host-side selection.
For SparseBEV we assume 400 queries for the nuImages ResNet-50 configuration and 900 for ResNet-101.
StreamPETR and PETRv2 use 900 in the estimates.
We model RayDN with 428 queries at low resolution and 900 at high resolution.
For Far3D we adapt the proposal and depth heads to six cameras and omit additional proposals beyond 900.
SOLOFusion with ResNet-101 uses 16 cached steps and either a $128^2$ or $256^2$ BEV grid.
For GeoBEV we assume eight frames and $256^2$ or $512^2$ cells.
Tracking estimates reuse the Sparse4D detector totals or assume six $640\times1600$ images, 500 detection queries and 20 active tracks for PF-Track and ADA-Track++.
Differences in training and operator coverage preclude precise efficiency comparisons.

\end{document}